\documentclass[letterpaper]{article} 
\usepackage{aaai2027}  
\usepackage[hyphens]{url}  
\usepackage{graphicx} 
\usepackage{natbib}  
\usepackage{caption} 
\usepackage{amsmath}
\usepackage{amssymb} 
\usepackage{multirow}
\usepackage{array}
\usepackage{booktabs}
\usepackage[table]{xcolor}

\usepackage{amsthm}
\usepackage{algorithm}
\usepackage{algorithmic}

\newtheorem{theorem}{Theorem}
\newtheorem{proposition}{Proposition}

\definecolor{bestcolor}{RGB}{204, 0, 0}
\definecolor{secondbestcolor}{RGB}{0, 0, 204}
\definecolor{deltacolor}{RGB}{0, 128, 0}

\newcommand{\best}[1]{\textbf{\textcolor{bestcolor}{\boldmath#1}}}
\newcommand{\secondbest}[1]{\textcolor{secondbestcolor}{\underline{#1}}}

\newcommand{\norm}[1]{\left\lVert #1 \right\rVert}

\title{PhaseOT: Structural Phase-Hypothesis Optimal Transport for Multivariate Time Series Forecasting}
\author{
    Muhammad Bilal Akram Dastagir\textsuperscript{\rm 1}\equalcontrib,
    Omer Tariq\textsuperscript{\rm 2}\equalcontrib,
    Saif Al-Kuwari\textsuperscript{\rm 1}
}
\affiliations{
    \textsuperscript{\rm 1}Qatar Center for Quantum Computing, College of Science and Engineering, Hamad Bin Khalifa University, Doha, Qatar\\
    \textsuperscript{\rm 2}Neubility, 115 Wangsimni-ro, Seongdong-gu, Seoul, Republic of Korea\\
    mdastagir@hbku.edu.qa, omer.tariq@neubility.co.kr, smalkuwari@hbku.edu.qa
}

\begin{document}

\maketitle

\begin{abstract}
 Multivariate time-series forecasting remains fragile under phase shifts, recurring regimes, and non-stationary dynamics. Existing approaches commonly encode local history into a single latent state or retrieve one matching pattern, limiting their ability to represent several plausible temporal phases. We propose PhaseOT, a forecasting framework that formulates global temporal reasoning as structural phase-hypothesis alignment. PhaseOT constructs multiple candidate trajectories from a learnable global phase memory and compares them with the current history using a joint cost over value, slope, curvature, and cyclic offset. A differentiable entropic Sinkhorn solver computes a globally normalized transport plan between local temporal states and candidate phases. Barycentric projection produces an aligned phase representation, while the expected transport cost and entropy provide a confidence signal that controls its fusion with local history. A low-rank channel mixer supports scalable multivariate interaction without constructing a dense channel-dependency matrix. Compared with nine baselines on eight benchmarks, PhaseOT consistently ranks consistently among the two strongest methods in average MSE and MAE across all eight datasets, while maintaining controlled memory growth on high-dimensional data. Structural-cost ablations identify value matching as the dominant cue, with smaller gains from the derivative terms, while phase-resolution ablations validate globally coupled transport and the learned phase prior.
\end{abstract}

\begin{links}
    \link{Code}{https://github.com/Dr-Bilz/PhaseOT}
    \link{Datasets}{https://github.com/thuml/Time-Series-Library}
\end{links}

\section{Introduction}
\label{sec:introduction}

Multivariate time-series forecasting underlies decision-making in energy systems, transportation, weather monitoring, finance, healthcare, and large-scale sensor networks, where reliable long-horizon predictions support planning and resource allocation and inaccurate ones propagate into costly downstream decisions \cite{lim2021survey,benidis2023survey}. The task remains difficult because real-world multivariate sequences are high-dimensional and non-stationary, and the temporal patterns that govern them recur at phases that drift over time.

Linear, Transformer-based, periodic, and retrieval-augmented architectures have each advanced forecasting accuracy substantially \cite{zeng2023dlinear,zhou2021informer,wu2021autoformer,zhou2022fedformer,nie2023patchtst,wu2023timesnet,liu2024itransformer,wang2024timemixer,wang2024timexer,lin2024cyclenet,hu2025timefilter,cao2026gtr}. %
\begin{figure}[t]
\centering
\includegraphics[width=\columnwidth]{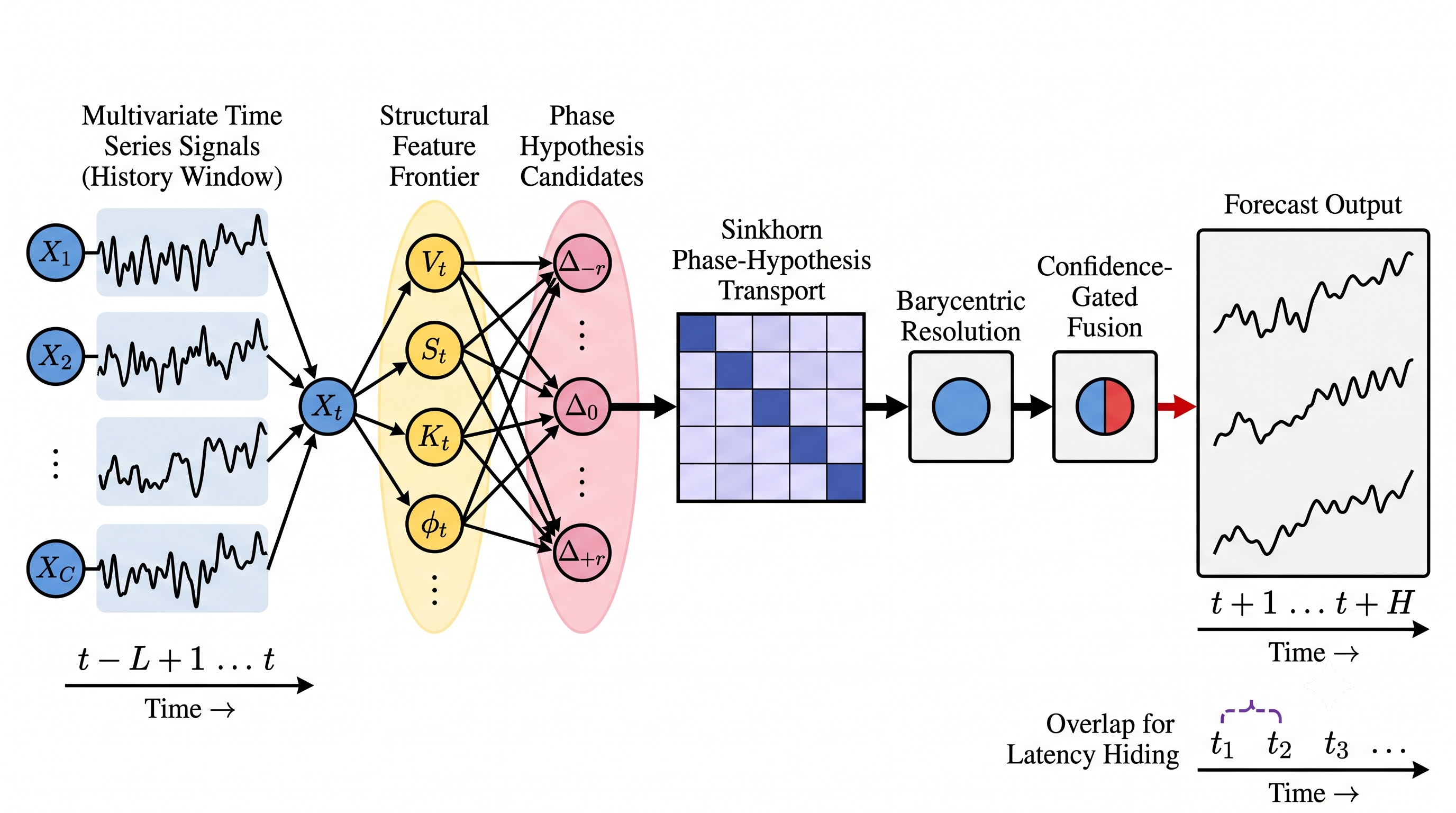}
\caption{Overview of PhaseOT for multivariate time-series forecasting.}
\label{fig:overview}
\end{figure}%
Beneath this diversity, however, nearly all of them resolve the temporal-matching problem in the same manner: whatever evidence the local history offers is ultimately collapsed onto a single commitment, be it one latent code, one cyclic position, or one retrieved segment, before the residual forecasting problem is solved. Distribution shifts, delayed responses, missing observations, and systematic lags among variables routinely leave several nearby phases equally plausible for the same window \cite{kim2022revin,liu2024itransformer,benidis2023survey}, and a model that commits early has no mechanism to recover from a wrong commitment; it can only be locally accurate around it. Compounding this limitation, the same architectures that make this commitment tend to model cross-channel structure through pairwise attention or explicit graphs, whose cost scales with the square of the channel count \cite{liu2024itransformer,han2024softs,han2024mcformer}, an expense that becomes prohibitive precisely on the high-dimensional benchmarks, such as Electricity (321 channels) and Traffic (862 channels), where cross-channel signal is richest. Progress on either axis in isolation therefore leaves the other unaddressed: an effective framework must treat phase ambiguity as something to be represented and reconciled, not resolved by assumption, while scaling to hundreds of interacting channels.

We propose \textbf{PhaseOT}, which reformulates global temporal reasoning as structural phase-hypothesis alignment rather than nearest-match retrieval. PhaseOT assumes a predetermined dominant cycle length $P$ and a known calendar index, and resolves phase offsets within $\pm r_p$ steps of that index; it does not discover periods. Given a local history, PhaseOT retrieves multiple candidate trajectories from a learnable global phase memory and scores each against that history using a joint structural cost over value, slope, curvature, and relative phase. A differentiable entropic optimal transport solver \cite{cuturi2013sinkhorn,peyre2019computational} then computes a globally normalized transport plan between local states and candidate phases, so that competing hypotheses are weighed against one another rather than pruned in advance. Barycentric projection under this plan yields a single aligned global representation, while the plan's expected cost and entropy furnish an intrinsic confidence signal that adaptively gates fusion with local history. A low-rank channel mixer completes the design, giving PhaseOT scalable multivariate interaction without materializing a dense channel-dependency matrix.

On eight benchmark datasets, ranging from the low-dimensional ETT series to the 862-channel Traffic benchmark, PhaseOT delivers competitive accuracy with favorable efficiency. Our contributions are as follows:

\begin{itemize}
    \item We introduce \textbf{structural phase-hypothesis alignment}, a formulation of global temporal reasoning that represents the current observation through multiple plausible phase trajectories and resolves their competition jointly, rather than collapsing to a single nearest match.

    \item We propose \textbf{PhaseOT}, which constructs a joint structural cost over value, slope, curvature, and relative phase and applies differentiable entropic optimal transport to produce a globally coherent alignment between local temporal states and candidate phases.

    \item We develop an uncertainty-aware barycentric resolution mechanism in which the transport plan yields both an aligned global phase representation and an intrinsic confidence signal, enabling adaptive local-global fusion and rendering the model's phase decisions inspectable.

    \item On eight multivariate forecasting benchmarks, PhaseOT achieves the best or second-best average MAE on every dataset. Structural-cost ablations identify value matching as the dominant alignment cue, while phase-resolution ablations demonstrate the benefits of globally coupled transport and a history-conditioned phase prior.
\end{itemize}

\begin{figure*}[t]
\centering
\includegraphics[width=\textwidth]{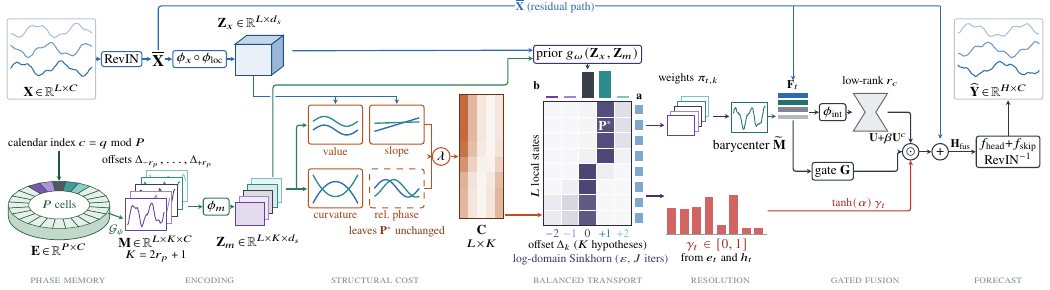}
\caption{\textbf{PhaseOT architecture.} Multiple trajectories retrieved from a global phase memory are compared
with the local history using value, slope, curvature, and relative-phase costs. Log-domain optimal transport produces a phase posterior for barycentric aggregation and confidence-gated fusion, followed by low-rank channel mixing and forecasting.}
\label{fig:framework}
\end{figure*}



\section{Related Work}
\label{sec:related_work}

\subsection{Multivariate Forecasting}

Multivariate forecasting has progressed from recurrent and convolutional models to Transformer, state-space, graph, and MLP architectures that extend long-range dependency modeling through sparse attention, decomposition, frequency modeling, patching, and variate-wise tokenization \cite{zhou2021informer,wu2021autoformer,zhou2022fedformer,nie2023patchtst,liu2024itransformer}, multiscale seasonal-trend mixing \cite{wang2024timemixer,nanomst}, linear-complexity series-core fusion \cite{han2024softs}, shifted-query inter-variable correlation \cite{lin2025tqnet}, and bidirectional selective state-space modeling \cite{wang2025smamba}. Channel-independent designs such as DLinear, PatchTST, and CycleNet trade cross-channel signal for robustness \cite{zeng2023dlinear,nie2023patchtst,lin2024cyclenet}, whereas TimeFilter constructs patch-level spatial, temporal, and spatial-temporal relations and dynamically filters task-relevant dependencies \cite{hu2025timefilter}. Both directions sidestep the quadratic computation and memory growth of dense cross-channel attention or explicit graph construction \cite{liu2024itransformer,han2024softs}, but at the cost of either discarding cross-channel information entirely or filtering it heuristically rather than modeling it at scale.

\subsection{Non-Stationarity, Periodicity, and Retrieval}

Non-stationarity is typically handled through normalization, as in RevIN \cite{kim2022revin}, the Non-stationary Transformer \cite{liu2022nonstationary}, and DTAF \cite{lu2026dtaf}, or through explicit decomposition into trend and seasonal components, as in Autoformer, FEDformer, DLinear \cite{wu2021autoformer,zhou2022fedformer,zeng2023dlinear}, TimesNet \cite{wu2023timesnet}, and TimeMixer \cite{wang2024timemixer}. CycleNet takes periodicity further by learning explicit recurrent cycle templates and forecasting only the residual after subtracting the cycle indexed by a known phase \cite{lin2024cyclenet}; this is effective when the phase index is reliable, but it commits to that single cyclic position before the residual is even modeled. Retrieval-based methods look beyond the local window rather than within it: RAFT retrieves similar historical subsequences together with their future continuations \cite{han2025raft}, and GTR retrieves and aligns a single globally relevant temporal segment to extend limited local context at low additional cost \cite{cao2026gtr}. What unites CycleNet's fixed phase index and GTR's single retrieved segment is that both settle on one candidate before reconciliation with local evidence occurs, leaving no mechanism to represent, weigh, or recover from competing phase hypotheses.

\subsection{Temporal Alignment and PhaseOT}

Dynamic Time Warping produces a hard, monotonic alignment between two sequences \cite{sakoe1978dynamic}; optimal transport instead matches distributions under a ground cost \cite{villani2008optimal,peyre2019computational}, and entropic regularization renders this matching differentiable via Sinkhorn iterations \cite{cuturi2013sinkhorn}. Existing applications of these tools generally align two complete sequences or two latent distributions through pointwise distances, a setting ill-suited to reconciling a handful of discrete, semantically distinct hypotheses about a single local window. PhaseOT repurposes optimal transport for exactly this task: the candidate phases retrieved from the global memory are treated as competing structural hypotheses, and a globally normalized transport plan, rather than a hard alignment or a nearest-neighbor rule, apportions support across them jointly, with the plan's cost and entropy doubling as a confidence estimate for the resulting fusion.

\section{Methodology}
\label{sec:method}

\subsection{Problem Formulation}

Let $\mathbf{X}\in\mathbb{R}^{L\times C}$ denote a multivariate history
of length $L$ with $C$ variables, and let
$\mathbf{Y}\in\mathbb{R}^{H\times C}$ be the future sequence over the
forecast horizon $H$. The objective is

\begin{equation}
\widehat{\mathbf{Y}}
=
f_{\theta}(\mathbf{X}),
\qquad
\widehat{\mathbf{Y}}\in\mathbb{R}^{H\times C},
\label{eq:forecast_problem}
\end{equation}

where $f_{\theta}$ is learned from historical input--future pairs.
Real-world sequences often exhibit recurring dynamics whose observed
phase is displaced by delayed responses, missing measurements,
asynchronous variables, or changing regimes. Normalization methods
reduce sample-specific distribution shifts \cite{kim2022revin}, while
periodic forecasting methods learn reusable cyclic structure
\cite{lin2024cyclenet}. However, assigning every observation to one
predetermined phase can be unreliable when several nearby cycle
positions explain the same history. PhaseOT therefore maintains
multiple phase hypotheses and resolves them jointly before forecasting.

\subsection{Framework Overview}

PhaseOT consists of reversible normalization, local encoding, global
phase-hypothesis retrieval, structural optimal transport, barycentric
phase resolution, confidence-controlled fusion, and forecasting. Its
overall flow is

\begin{equation}
\begin{aligned}
&\mathbf{X}
\rightarrow
\mathbf{H}_{\mathrm{loc}},
\qquad
(\mathbf{E},c)
\rightarrow
\mathbf{M},
\\
&(\mathbf{H}_{\mathrm{loc}},\mathbf{M})
\rightarrow
\mathbf{C}
\rightarrow
\mathbf{P}^{*}
\rightarrow
\widetilde{\mathbf{M}}
\rightarrow
\mathbf{H}_{\mathrm{fus}}
\rightarrow
\widehat{\mathbf{Y}},
\end{aligned}
\label{eq:phaseot_pipeline}
\end{equation}
where $\mathbf{M}$ is retrieved from the memory $\mathbf{E}$ at
calendar index $c$ (Eq.~\ref{eq:candidate_retrieval}), not from
$\mathbf{H}_{\mathrm{loc}}$.

We first apply reversible instance normalization \cite{kim2022revin}:

\begin{equation}
\overline{\mathbf{X}}
=
\frac{\mathbf{X}-\boldsymbol{\mu}}
{\sqrt{\boldsymbol{\sigma}^{2}+\epsilon}},
\qquad
\mathbf{H}_{\mathrm{loc}}
=
\phi_{\mathrm{loc}}(\overline{\mathbf{X}})
\in\mathbb{R}^{L\times d},
\label{eq:normalization_local}
\end{equation}

where $\boldsymbol{\mu}$ and $\boldsymbol{\sigma}^{2}$ are computed
along the temporal dimension and $\phi_{\mathrm{loc}}$ is a lightweight
local encoder.

\subsection{Global Phase Memory and Hypothesis Retrieval}

PhaseOT maintains a learnable global cycle memory

\begin{equation}
\mathbf{E}
=
[\mathbf{e}_{0},\ldots,\mathbf{e}_{P-1}]
\in\mathbb{R}^{P\times C},
\label{eq:cycle_memory}
\end{equation}

where $P$ is the assumed calendar cycle length, fixed a priori from the
dataset sampling frequency, and each row represents a learnable
multivariate state at one cyclic position. We use $P=24$ for ETTh1,
ETTh2, Weather, and Solar; $P=96$ for ETTm1 and ETTm2; and $P=168$ for
Electricity and Traffic. Unlike CycleNet, which uses
the cycle component associated with a predetermined phase index
\cite{lin2024cyclenet}, PhaseOT retrieves a neighborhood of plausible
phases. For a window beginning at absolute temporal index $q$, the initial phase
is $c=q\bmod P$, and the phase at position $t$ is $(q+t)\bmod P$.
This deterministic indexing uses no future observations. Offsets
$\Delta_k\in\{-r_p,\ldots,r_p\}$ around $c$ define
$K=2r_p+1$ hypotheses:

\begin{equation}
\begin{aligned}
\mathbf{M}_{t,k}
&=
\mathcal{G}_{\psi}
\left(
\mathbf{E}
\left[
(c+t+\Delta_k)\bmod P
\right]
\right),
\\
\mathbf{M}
&\in\mathbb{R}^{L\times K\times C},
\end{aligned}
\label{eq:candidate_retrieval}
\end{equation}

where $\mathcal{G}_{\psi}$ is a depthwise temporal refinement operator.
Thus, every local temporal state is paired with several candidate phase
states rather than one fixed cyclic position.

\subsection{Structural Phase Cost}

Value-only similarity can favor candidates with similar amplitudes but
different temporal evolution. PhaseOT therefore compares value, slope,
curvature, and relative phase. Local and candidate representations are
first projected into a shared structural space:

\begin{equation}
\mathbf{Z}_{x}
=
\phi_x(\mathbf{H}_{\mathrm{loc}}),
\qquad
\mathbf{Z}_{m}
=
\phi_m(\mathbf{M}),
\label{eq:structural_projection}
\end{equation}

where
$\mathbf{Z}_{x}\in\mathbb{R}^{L\times d_s}$ and
$\mathbf{Z}_{m}\in\mathbb{R}^{L\times K\times d_s}$.
Let $\nabla$ and $\nabla^{2}$ denote first- and second-order temporal
differences. The structural cost is

\begin{equation}
\begin{aligned}
C_{t,k}
&=
\lambda_v
\norm{\mathbf{Z}_{x,t}-\mathbf{Z}_{m,t,k}}_2^2
+
\lambda_s
\norm{\nabla\mathbf{Z}_{x,t}
-\nabla\mathbf{Z}_{m,t,k}}_2^2
\\
&\quad+
\lambda_c
\norm{\nabla^2\mathbf{Z}_{x,t}
-\nabla^2\mathbf{Z}_{m,t,k}}_2^2
+
\lambda_p
\frac{d_{\mathrm{cyc}}(0,\Delta_k)^2}{P^2},
\end{aligned}
\label{eq:structural_cost}
\end{equation}

where $d_{\mathrm{cyc}}$ is the circular distance and the nonnegative
weights $\lambda_v,\lambda_s,\lambda_c,\lambda_p$ are learned through
normalized Softplus parameters. Circular distance prevents phases near
the cycle boundary from being treated as far apart. The slope and
curvature terms separate trajectories that agree in level but differ in direction or
turning behavior; the offset term acts mainly through confidence
(see below).

\subsection{Structural Phase-Hypothesis Optimal Transport}

The $L$ local states and $K$ candidate hypotheses are treated as two
discrete distributions. We use a uniform source marginal
$\mathbf{a}=L^{-1}\mathbf{1}_L$ and a history-conditioned candidate
marginal

\begin{equation}
\mathbf{b}
=
\operatorname{Softmax}
\left(
g_{\omega}(\mathbf{Z}_{x},\mathbf{Z}_{m})
\right)
\in\Delta^{K},
\label{eq:transport_marginals}
\end{equation}

where $g_{\omega}$ summarizes the local history and candidate
trajectories. Given
$\mathbf{C}\in\mathbb{R}^{L\times K}$, PhaseOT solves

\begin{equation}
\begin{aligned}
\mathbf{P}^{*}
=
\underset{\mathbf{P}\in\Pi(\mathbf{a},\mathbf{b})}
{\arg\min}
\;&
\langle\mathbf{P},\mathbf{C}\rangle
-
\varepsilon\mathcal{H}(\mathbf{P}),
\\
\Pi(\mathbf{a},\mathbf{b})
=
\bigl\{
\mathbf{P}\geq 0
\mid\;&
\mathbf{P}\mathbf{1}_{K}=\mathbf{a},
\\[-2pt]
&
\mathbf{P}^{\top}\mathbf{1}_{L}=\mathbf{b}
\bigr\},
\end{aligned}
\label{eq:entropic_ot}
\end{equation}

where
$\mathcal{H}(\mathbf{P})
=
-\sum_{t,k}P_{t,k}\log(P_{t,k}+\epsilon)$.
Entropic optimal transport provides a smooth, differentiable, and
globally normalized correspondence \cite{cuturi2013sinkhorn,
peyre2019computational}. Unlike independent nearest-neighbor retrieval,
the transport plan jointly allocates mass across the complete temporal
window and all candidate phases.

Because each row of $\mathbf{P}^{*}$ sums to $1/L$, the temporal
posterior over hypotheses is

\begin{equation}
\pi_{t,k}
=
\frac{P^{*}_{t,k}}
{\sum_{j=1}^{K}P^{*}_{t,j}+\epsilon}.
\label{eq:phase_posterior}
\end{equation}

\subsection{Barycentric Resolution and Transport Confidence}

The phase-aligned representation is obtained through barycentric
projection:

\begin{equation}
\widetilde{\mathbf{M}}_{t}
=
\sum_{k=1}^{K}
\pi_{t,k}\mathbf{M}_{t,k}.
\label{eq:barycentric_resolution}
\end{equation}

This preserves information from several plausible phase trajectories
and reduces to single-phase retrieval when the posterior becomes
concentrated.

PhaseOT derives reliability directly from the same transport plan.
Expected structural mismatch and normalized allocation entropy are
combined as

\begin{equation}
\begin{aligned}
e_t
&=
\sum_{k=1}^{K}\pi_{t,k}C_{t,k},
\qquad
h_t
=
-
\frac{
\sum_{k=1}^{K}
\pi_{t,k}\log(\pi_{t,k}+\epsilon)
}{
\log K
},
\\
\gamma_t
&=
\exp
\left(
-\frac{e_t}{s+\epsilon}
\right)
(1-h_t),
\end{aligned}
\label{eq:transport_confidence}
\end{equation}

where $s$ is the detached sample-wise mean of $e_t$, and $h_t=0$ when $K=1$. Thus,
$0\leq\gamma_t\leq1$, and confidence decreases when the candidates are
structurally inconsistent (large $e_t$) or the transport posterior is
diffuse (large $h_t$).

Row-normalizing $\mathbf{P}^{*}$ gives
$\pi_{t,k}\propto\exp\bigl((g_k-C_{t,k})/\varepsilon\bigr)$, where $g_k$
is the Sinkhorn dual potential of the candidate marginal. A row-wise
Softmax would apply the prior independently at each temporal state;
optimal transport instead fixes each hypothesis's window-level mass to
$b_k$ and lets the structural cost decide where that mass is used.
Hence the offset term in Eq.~\ref{eq:structural_cost}, which depends
only on $k$, adds a constant to the transport objective and leaves
$\mathbf{P}^{*}$ unchanged at convergence; it acts through the
normalized cost weights and through $e_t$ in $\gamma_t$.

\subsection{Confidence-Controlled Low-Rank Fusion}

The local history and the resolved phase representation are combined
through agreement- and discrepancy-aware features:

\begin{equation}
\mathbf{F}_{t}
=
\operatorname{Concat}
\left[
\overline{\mathbf{X}}_{t},
\widetilde{\mathbf{M}}_{t},
\overline{\mathbf{X}}_{t}-\widetilde{\mathbf{M}}_{t},
\overline{\mathbf{X}}_{t}\odot\widetilde{\mathbf{M}}_{t}
\right].
\label{eq:interaction_features}
\end{equation}

A lightweight interaction network produces
$\mathbf{U}_{t}=\phi_{\mathrm{int}}(\mathbf{F}_{t})$.
To avoid dense $\mathcal{O}(C^{2})$ channel interaction, PhaseOT uses

\begin{equation}
\begin{aligned}
\mathbf{U}^{c}_{t}
&=
\mathbf{W}_{\mathrm{up}}
\sigma
\left(
\mathbf{W}_{\mathrm{down}}\mathbf{U}_{t}
\right),
\\
\mathbf{H}_{\mathrm{fus},t}
&=
\overline{\mathbf{X}}_{t}
+
\tanh(\alpha)\gamma_t\mathbf{G}_{t}
\odot
\left(
\mathbf{U}_{t}
+
\beta\mathbf{U}^{c}_{t}
\right),
\end{aligned}
\label{eq:low_rank_fusion}
\end{equation}

where
$\mathbf{W}_{\mathrm{down}}\in\mathbb{R}^{r_c\times C}$,
$\mathbf{W}_{\mathrm{up}}\in\mathbb{R}^{C\times r_c}$,
$r_c\ll C$, $\sigma$ is GELU,
$\mathbf{G}_{t}=\operatorname{Sigmoid}
(g_{\mathrm{gate}}(\mathbf{F}_{t}))$,
and $\alpha,\beta$ are learnable scalars that respectively calibrate
the overall gate magnitude and the contribution of the low-rank
channel correction.
This factorization reduces channel interaction to
$\mathcal{O}(LCr_c)$, supporting datasets with hundreds of variables.
The residual form also provides a safe fallback: when phase confidence
is low, the global correction diminishes and the representation remains
close to the local history.

\begin{table*}[t]
\centering
\small
\setlength{\tabcolsep}{3pt}
\resizebox{\textwidth}{!}{
\begin{tabular}{c@{\hspace{1pt}}c|cc|cc|cc|cc|cc|cc|cc|cc|cc|cc}
\hline
&\multirow{2}{*}{Horizon}
& \multicolumn{2}{c|}{\textbf{PhaseOT}}
& \multicolumn{2}{c|}{\textbf{DTAF}}
& \multicolumn{2}{c|}{\textbf{GTR}}
& \multicolumn{2}{c|}{\textbf{TimeFilter}}
& \multicolumn{2}{c|}{\textbf{RAFT}}
& \multicolumn{2}{c|}{\textbf{TimeXer}}
& \multicolumn{2}{c|}{\textbf{iTransformer}}
& \multicolumn{2}{c|}{\textbf{CycleNet}}
& \multicolumn{2}{c|}{\textbf{PatchTST}}
& \multicolumn{2}{c}{\textbf{DLinear}} \\

& & \multicolumn{2}{c|}{(Ours)}
& \multicolumn{2}{c|}{(AAAI 2026)}
& \multicolumn{2}{c|}{(ICLR 2026)}
& \multicolumn{2}{c|}{(ICML 2025)}
& \multicolumn{2}{c|}{(ICML 2025)}
& \multicolumn{2}{c|}{(NeurIPS 2024)}
& \multicolumn{2}{c|}{(ICLR 2024)}
& \multicolumn{2}{c|}{(NeurIPS 2024)}
& \multicolumn{2}{c|}{(ICLR 2023)}
& \multicolumn{2}{c}{(AAAI 2023)} \\
\cline{3-22}

&
& MSE & MAE
& MSE & MAE
& MSE & MAE
& MSE & MAE
& MSE & MAE
& MSE & MAE
& MSE & MAE
& MSE & MAE
& MSE & MAE
& MSE & MAE \\ \hline

\multirow{4}{*}{\rotatebox{90}{ETTh1}} & 96 & \best{0.3618} & 0.3943 & 0.3813 & \best{0.3856} & \secondbest{0.3670} & \secondbest{0.3910} & 0.3700 & 0.3940 & 0.3760 & 0.4010 & 0.3820 & 0.4030 & 0.3860 & 0.4050 & 0.3750 & 0.3950 & 0.4140 & 0.4190 & 0.3860 & 0.4000 \\
& 192 & \best{0.4005} & \secondbest{0.4193} & 0.4222 & \best{0.4147} & 0.4200 & 0.4210 & \secondbest{0.4130} & 0.4200 & 0.4170 & 0.4240 & 0.4290 & 0.4350 & 0.4410 & 0.4360 & 0.4360 & 0.4280 & 0.4600 & 0.4450 & 0.4370 & 0.4320 \\
& 336 & \best{0.4238} & \best{0.4349} & 0.4754 & \secondbest{0.4356} & 0.4760 & 0.4470 & \secondbest{0.4500} & 0.4400 & 0.4540 & 0.4410 & 0.4680 & 0.4480 & 0.4870 & 0.4580 & 0.4960 & 0.4550 & 0.5010 & 0.4660 & 0.4810 & 0.4590 \\
& 720 & \best{0.4354} & 0.4597 & 0.4826 & \secondbest{0.4583} & 0.4930 & 0.4760 & \secondbest{0.4480} & \best{0.4570} & 0.4650 & 0.4650 & 0.4690 & 0.4610 & 0.5030 & 0.4910 & 0.5200 & 0.4840 & 0.5000 & 0.4880 & 0.5190 & 0.5160 \\
\cline{2-22}
& Avg & \best{0.4054} & \secondbest{0.4270} & 0.4404 & \best{0.4235} & 0.4390 & 0.4338 & \secondbest{0.4202} & 0.4278 & 0.4280 & 0.4328 & 0.4370 & 0.4368 & 0.4543 & 0.4475 & 0.4568 & 0.4405 & 0.4688 & 0.4545 & 0.4557 & 0.4518 \\ \hline

\multirow{4}{*}{\rotatebox{90}{ETTh2}} & 96 & \best{0.2735} & \secondbest{0.3344} & 0.2852 & \best{0.3293} & 0.2900 & 0.3420 & \secondbest{0.2830} & 0.3370 & 0.2890 & 0.3420 & 0.2860 & 0.3380 & 0.2970 & 0.3490 & 0.2980 & 0.3440 & 0.3020 & 0.3480 & 0.3330 & 0.3870 \\
& 192 & \best{0.3324} & \best{0.3745} & 0.3651 & \secondbest{0.3798} & \secondbest{0.3620} & 0.3890 & \secondbest{0.3620} & 0.3920 & 0.3820 & 0.4000 & 0.3630 & 0.3890 & 0.3800 & 0.4000 & 0.3720 & 0.3960 & 0.3880 & 0.4000 & 0.4770 & 0.4760 \\
& 336 & \best{0.3634} & \best{0.4017} & 0.4099 & \secondbest{0.4163} & 0.4140 & 0.4290 & \secondbest{0.4040} & 0.4240 & 0.4240 & 0.4390 & 0.4140 & 0.4230 & 0.4280 & 0.4320 & 0.4310 & 0.4390 & 0.4260 & 0.4330 & 0.5940 & 0.5410 \\
& 720 & \best{0.3913} & \best{0.4228} & 0.4103 & \secondbest{0.4286} & 0.4230 & 0.4420 & \secondbest{0.4070} & 0.4330 & 0.4330 & 0.4570 & 0.4080 & 0.4320 & 0.4270 & 0.4450 & 0.4500 & 0.4580 & 0.4310 & 0.4460 & 0.8310 & 0.6570 \\
\cline{2-22}
& Avg & \best{0.3401} & \best{0.3833} & 0.3676 & \secondbest{0.3885} & 0.3722 & 0.4005 & \secondbest{0.3640} & 0.3965 & 0.3820 & 0.4095 & 0.3677 & 0.3955 & 0.3830 & 0.4065 & 0.3878 & 0.4093 & 0.3867 & 0.4068 & 0.5587 & 0.5152 \\ \hline

\multirow{4}{*}{\rotatebox{90}{ETTm1}} & 96 & \best{0.2744} & \best{0.3247} & 0.3195 & \secondbest{0.3439} & \secondbest{0.3050} & 0.3490 & 0.3130 & 0.3540 & 0.3250 & 0.3690 & 0.3180 & 0.3560 & 0.3340 & 0.3680 & 0.3190 & 0.3600 & 0.3290 & 0.3670 & 0.3450 & 0.3720 \\
& 192 & \best{0.3189} & \best{0.3521} & 0.3713 & \secondbest{0.3712} & \secondbest{0.3490} & 0.3750 & 0.3560 & 0.3800 & 0.3640 & 0.3880 & 0.3620 & 0.3830 & 0.3770 & 0.3910 & 0.3600 & 0.3810 & 0.3670 & 0.3850 & 0.3800 & 0.3890 \\
& 336 & \secondbest{0.3846} & \best{0.3855} & 0.3953 & \secondbest{0.3897} & \best{0.3800} & 0.3980 & 0.3860 & 0.4020 & 0.3910 & 0.4070 & 0.3950 & 0.4070 & 0.4260 & 0.4200 & 0.3890 & 0.4030 & 0.3990 & 0.4100 & 0.4130 & 0.4130 \\
& 720 & 0.4518 & \best{0.4242} & 0.4552 & \secondbest{0.4247} & \best{0.4350} & 0.4360 & 0.4520 & 0.4370 & \secondbest{0.4440} & 0.4380 & 0.4520 & 0.4410 & 0.4910 & 0.4590 & 0.4470 & 0.4410 & 0.4540 & 0.4390 & 0.4740 & 0.4530 \\
\cline{2-22}
& Avg & \best{0.3574} & \best{0.3716} & 0.3853 & \secondbest{0.3824} & \secondbest{0.3672} & 0.3895 & 0.3768 & 0.3933 & 0.3810 & 0.4005 & 0.3817 & 0.3967 & 0.4070 & 0.4095 & 0.3788 & 0.3963 & 0.3872 & 0.4002 & 0.4030 & 0.4068 \\ \hline

\multirow{4}{*}{\rotatebox{90}{ETTm2}} & 96 & \secondbest{0.1664} & \best{0.2452} & 0.1761 & 0.2528 & 0.1680 & 0.2490 & 0.1690 & 0.2550 & 0.1760 & 0.2640 & 0.1710 & 0.2560 & 0.1800 & 0.2640 & \best{0.1630} & \secondbest{0.2460} & 0.1750 & 0.2590 & 0.1930 & 0.2920 \\
& 192 & \secondbest{0.2311} & \best{0.2889} & 0.2439 & 0.2988 & 0.2320 & 0.2920 & 0.2350 & 0.2990 & 0.2410 & 0.3060 & 0.2370 & 0.2990 & 0.2500 & 0.3090 & \best{0.2290} & \secondbest{0.2900} & 0.2410 & 0.3020 & 0.2840 & 0.3620 \\
& 336 & 0.2922 & \secondbest{0.3289} & 0.3046 & 0.3367 & \secondbest{0.2870} & 0.3300 & 0.2930 & 0.3360 & 0.3020 & 0.3450 & 0.2960 & 0.3380 & 0.3110 & 0.3480 & \best{0.2840} & \best{0.3270} & 0.3050 & 0.3430 & 0.3690 & 0.4270 \\
& 720 & \secondbest{0.3863} & \best{0.3872} & 0.4050 & 0.3966 & \best{0.3860} & \secondbest{0.3900} & 0.3900 & 0.3930 & 0.4040 & 0.4050 & 0.3920 & 0.3940 & 0.4120 & 0.4070 & 0.3890 & 0.3910 & 0.4020 & 0.4000 & 0.5540 & 0.5220 \\
\cline{2-22}
& Avg & 0.2690 & \best{0.3126} & 0.2824 & 0.3212 & \secondbest{0.2682} & 0.3153 & 0.2718 & 0.3208 & 0.2808 & 0.3300 & 0.2740 & 0.3217 & 0.2883 & 0.3320 & \best{0.2663} & \secondbest{0.3135} & 0.2807 & 0.3260 & 0.3500 & 0.4007 \\ \hline

\multirow{4}{*}{\rotatebox{90}{Weather}} & 96 & 0.1556 & \best{0.1935} & 0.1780 & 0.2117 & \secondbest{0.1540} & 0.2000 & \best{0.1530} & \secondbest{0.1990} & 0.1850 & 0.2410 & 0.1570 & 0.2050 & 0.1740 & 0.2140 & 0.1580 & 0.2030 & 0.1770 & 0.2100 & 0.1960 & 0.2550 \\
& 192 & \secondbest{0.2038} & \best{0.2382} & 0.2219 & 0.2495 & \best{0.2020} & \secondbest{0.2440} & \best{0.2020} & 0.2460 & 0.2370 & 0.2870 & 0.2040 & 0.2470 & 0.2210 & 0.2540 & 0.2070 & 0.2470 & 0.2250 & 0.2500 & 0.2370 & 0.2960 \\
& 336 & 0.2654 & \best{0.2855} & 0.2769 & 0.2895 & \best{0.2590} & \secondbest{0.2870} & \secondbest{0.2600} & 0.2890 & 0.2900 & 0.3270 & 0.2610 & 0.2900 & 0.2780 & 0.2960 & 0.2620 & 0.2890 & 0.2780 & 0.2900 & 0.2830 & 0.3350 \\
& 720 & 0.3483 & \secondbest{0.3397} & 0.3519 & \best{0.3391} & \secondbest{0.3410} & 0.3420 & 0.3420 & 0.3410 & 0.3670 & 0.3800 & \best{0.3400} & 0.3410 & 0.3580 & 0.3490 & 0.3440 & 0.3440 & 0.3540 & 0.3400 & 0.3450 & 0.3810 \\
\cline{2-22}
& Avg & 0.2433 & \best{0.2642} & 0.2572 & 0.2724 & \best{0.2390} & \secondbest{0.2682} & \secondbest{0.2393} & 0.2687 & 0.2698 & 0.3088 & 0.2405 & 0.2707 & 0.2578 & 0.2782 & 0.2428 & 0.2708 & 0.2585 & 0.2725 & 0.2652 & 0.3167 \\ \hline

\multirow{4}{*}{\rotatebox{90}{Electricity}} & 96 & 0.1409 & 0.2326 & 0.1832 & 0.2579 & \secondbest{0.1340} & \best{0.2290} & \best{0.1330} & \secondbest{0.2300} & 0.1520 & 0.2570 & 0.1400 & 0.2420 & 0.1480 & 0.2400 & 0.1360 & \best{0.2290} & 0.1810 & 0.2700 & 0.1970 & 0.2820 \\
& 192 & 0.1576 & 0.2473 & 0.1893 & 0.2703 & \best{0.1520} & \secondbest{0.2450} & \secondbest{0.1540} & 0.2480 & 0.1560 & 0.2570 & 0.1570 & 0.2560 & 0.1620 & 0.2530 & \best{0.1520} & \best{0.2440} & 0.1880 & 0.2740 & 0.1960 & 0.2850 \\
& 336 & \secondbest{0.1686} & \best{0.2609} & 0.2083 & 0.2882 & 0.1710 & 0.2640 & \best{0.1620} & \secondbest{0.2610} & 0.1710 & 0.2720 & 0.1760 & 0.2750 & 0.1780 & 0.2690 & 0.1700 & 0.2640 & 0.2040 & 0.2930 & 0.2090 & 0.3010 \\
& 720 & \secondbest{0.1961} & \secondbest{0.2846} & 0.2492 & 0.3230 & 0.2080 & 0.3000 & \best{0.1840} & \best{0.2840} & 0.2210 & 0.3000 & 0.2110 & 0.3060 & 0.2250 & 0.3170 & 0.2120 & 0.2990 & 0.2460 & 0.3240 & 0.2450 & 0.3330 \\
\cline{2-22}
& Avg & \secondbest{0.1658} & \secondbest{0.2563} & 0.2075 & 0.2848 & 0.1663 & 0.2595 & \best{0.1583} & \best{0.2557} & 0.1750 & 0.2715 & 0.1710 & 0.2697 & 0.1782 & 0.2697 & 0.1675 & 0.2590 & 0.2047 & 0.2903 & 0.2117 & 0.3002 \\ \hline

\multirow{4}{*}{\rotatebox{90}{Traffic}} & 96 & 0.4198 & \secondbest{0.2558} & 0.5102 & 0.3014 & 0.4400 & 0.2630 & \best{0.3750} & \best{0.2510} & \secondbest{0.3880} & 0.2650 & 0.4280 & 0.2710 & 0.3950 & 0.2680 & 0.4580 & 0.2960 & 0.4620 & 0.2900 & 0.6500 & 0.3960 \\
& 192 & 0.4553 & 0.2791 & 0.5036 & 0.2974 & 0.4540 & \secondbest{0.2740} & \best{0.3950} & \best{0.2620} & \secondbest{0.4000} & 0.2780 & 0.4480 & 0.2820 & 0.4170 & 0.2760 & 0.4570 & 0.2940 & 0.4660 & 0.2900 & 0.5980 & 0.3700 \\
& 336 & 0.4711 & 0.2858 & 0.5335 & 0.3084 & 0.4720 & \secondbest{0.2820} & \secondbest{0.4140} & \best{0.2710} & \best{0.4110} & 0.2870 & 0.4730 & 0.2890 & 0.4330 & 0.2830 & 0.4700 & 0.2990 & 0.4820 & 0.3000 & 0.6050 & 0.3730 \\
& 720 & 0.4828 & \secondbest{0.2917} & 0.5607 & 0.3278 & 0.5140 & 0.3010 & \best{0.4450} & \best{0.2890} & \secondbest{0.4560} & 0.3050 & 0.5160 & 0.3070 & 0.4670 & 0.3020 & 0.5020 & 0.3140 & 0.5140 & 0.3200 & 0.6450 & 0.3940 \\
\cline{2-22}
& Avg & 0.4572 & \secondbest{0.2781} & 0.5270 & 0.3087 & 0.4700 & 0.2800 & \best{0.4073} & \best{0.2682} & \secondbest{0.4138} & 0.2838 & 0.4662 & 0.2872 & 0.4280 & 0.2823 & 0.4718 & 0.3008 & 0.4810 & 0.3000 & 0.6245 & 0.3832 \\ \hline

\multirow{4}{*}{\rotatebox{90}{Solar}} & 96 & \secondbest{0.1888} & \best{0.2161} & 0.2323 & 0.2464 & \best{0.1760} & 0.2350 & 0.1930 & \secondbest{0.2230} & 0.2780 & 0.2780 & 0.2150 & 0.2950 & 0.2030 & 0.2370 & 0.1900 & 0.2470 & 0.2340 & 0.2860 & 0.2900 & 0.3780 \\
& 192 & 0.2217 & \best{0.2382} & 0.3145 & 0.3038 & \best{0.1930} & \secondbest{0.2440} & 0.2260 & 0.2490 & 0.2970 & 0.2970 & 0.2360 & 0.3010 & 0.2330 & 0.2610 & \secondbest{0.2100} & 0.2660 & 0.2670 & 0.3100 & 0.3200 & 0.3980 \\
& 336 & 0.2489 & \secondbest{0.2524} & 0.3243 & 0.2955 & \best{0.2010} & \best{0.2500} & 0.2350 & 0.2610 & 0.3110 & 0.3110 & 0.2520 & 0.3070 & 0.2480 & 0.2730 & \secondbest{0.2170} & 0.2660 & 0.2900 & 0.3150 & 0.3530 & 0.4150 \\
& 720 & 0.2490 & \secondbest{0.2541} & 0.3260 & 0.2982 & \best{0.2050} & \best{0.2510} & 0.2390 & 0.2680 & 0.3180 & 0.3250 & 0.2440 & 0.3050 & 0.2490 & 0.2750 & \secondbest{0.2230} & 0.2660 & 0.2890 & 0.3170 & 0.3560 & 0.4130 \\
\cline{2-22}
& Avg & 0.2271 & \best{0.2402} & 0.2993 & 0.2860 & \best{0.1938} & \secondbest{0.2450} & 0.2233 & 0.2502 & 0.3010 & 0.3028 & 0.2367 & 0.3020 & 0.2333 & 0.2615 & \secondbest{0.2100} & 0.2613 & 0.2700 & 0.3070 & 0.3297 & 0.4010 \\ \hline

\end{tabular}
}
\caption{Long-term forecasting results (input length 96; Avg is the mean
over the four horizons). PhaseOT and DTAF are run under the unified
TimeFilter protocol; TimeFilter results are from \citet{hu2025timefilter}
and those of the other seven baselines from \citet{cao2026gtr} (Table~7).
Best and second-best results are in \best{red} and \secondbest{blue}.}
\label{tab:full_results}
\end{table*}

\subsection{Forecasting and Training Objective}

A channel-shared forecasting head maps the fused history to the
prediction horizon, together with a direct temporal skip. The normalized
forecast is then restored using inverse RevIN:

\begin{equation}
\widehat{\mathbf{Y}}
=
\left[
f_{\mathrm{head}}(\mathbf{H}_{\mathrm{fus}})
+
f_{\mathrm{skip}}(\overline{\mathbf{X}})
\right]
\odot
\sqrt{\boldsymbol{\sigma}^{2}+\epsilon}
+
\boldsymbol{\mu}.
\label{eq:forecast_output}
\end{equation}

The model is trained using direct multi-step MSE with memory and
factor regularization:

\begin{equation}
\begin{aligned}
\mathcal{L}
&=
\frac{1}{BHC}
\sum_{i=1}^{B}
\norm{
\widehat{\mathbf{Y}}_{i}-\mathbf{Y}_{i}
}_{F}^{2}
\\
&\quad+
\eta\bigl(
\lambda_{\mathrm{sm}}\mathcal{L}_{\mathrm{sm}}
+
\lambda_{\mathrm{cyc}}\mathcal{L}_{\mathrm{cyc}}
+
\lambda_{\mathrm{orth}}\mathcal{L}_{\mathrm{orth}}
\bigr).
\end{aligned}
\label{eq:training_objective}
\end{equation}

The auxiliary terms $\mathcal{L}_{\mathrm{sm}}$, $\mathcal{L}_{\mathrm{cyc}}$,
and $\mathcal{L}_{\mathrm{orth}}$ respectively encourage smooth phase
evolution across consecutive cyclic positions in the global memory,
continuity of the memory across the cyclic boundary, and diversity
among the low-rank channel factors $\mathbf{W}_{\mathrm{down}}$ and
$\mathbf{W}_{\mathrm{up}}$. Because $\mathcal{L}_{\mathrm{sm}}$ is cyclic,
it already includes the boundary pair $(P{-}1,0)$, so
$\mathcal{L}_{\mathrm{cyc}}$ only re-weights it. We use
$\lambda_{\mathrm{sm}}=\lambda_{\mathrm{cyc}}=10^{-3}$,
$\lambda_{\mathrm{orth}}=10^{-4}$, and an overall auxiliary scale of
$0.05$; no entropy term is used.

\subsection{Computational Complexity}

Candidate retrieval, structural matching, Sinkhorn optimization, and
low-rank channel interaction require

\begin{equation}
\mathcal{O}
\left(
LKC
+
LKCd_s
+
JLK
+
LCr_c
\right),
\label{eq:phaseot_complexity}
\end{equation}

where $d_s$ is the structural dimension and $J$ is the number of
Sinkhorn iterations. Since $K$, $d_s$, $J$, and $r_c$ are small
architectural constants, the PhaseOT branch scales linearly with both
look-back length and channel count. It avoids the
$\mathcal{O}(L^{2})$ temporal attention matrix and the
$\mathcal{O}(C^{2})$ dense channel-interaction matrix.

\section{Experiments}
\label{sec:experiments}

\paragraph{Datasets.}
We evaluate PhaseOT on eight multivariate long-term forecasting
benchmarks: ETTh1, ETTh2, ETTm1, ETTm2, Weather, Electricity,
Traffic, and Solar. The four ETT datasets contain electricity
transformer measurements sampled hourly or every 15 minutes
\cite{zhou2021informer}. Weather contains 21 meteorological variables,
Electricity records the consumption of 321 clients, Traffic contains
road-occupancy measurements from 862 sensors, and Solar records
photovoltaic power generation. Following standard protocols
\cite{nie2023patchtst,liu2024itransformer,wang2024timexer}, we use
input length $L=96$, horizons $H\in\{96,192,336,720\}$, and the
official chronological splits.

\paragraph{Baselines.}
We compare PhaseOT with nine representative methods, from newest to oldest:
DTAF~\cite{lu2026dtaf}, GTR~\cite{cao2026gtr},
TimeFilter~\cite{hu2025timefilter}, RAFT~\cite{han2025raft},
TimeXer~\cite{wang2024timexer},
iTransformer~\cite{liu2024itransformer},
CycleNet~\cite{lin2024cyclenet},
PatchTST~\cite{nie2023patchtst}, and
DLinear~\cite{zeng2023dlinear}. They cover adaptive, retrieval-based,
graph, exogenous, variate-wise, cyclic, patch-based, and linear
forecasting. Results for seven baselines follow \citet{cao2026gtr}, and
those for TimeFilter follow \citet{hu2025timefilter}.

\paragraph{Implementation Details.}
PhaseOT is evaluated on an NVIDIA RTX A6000 using the unified
TimeFilter protocol~\cite{hu2025timefilter}. One architectural configuration
($K{=}7$, $\varepsilon{=}0.15$, $J{=}8$, $d_s{=}32$) is shared across
all eight datasets, with $r_c=\min(16,C)$; optimization settings are
selected on validation data. PhaseOT is trained with
AdamW and early stopping, and results are averaged over three runs.
MSE and MAE are computed on the dataset-standardized scale, as in
TimeFilter. The cycle length $P$ is fixed
from the sampling frequency and calendar convention before training,
without FFT, autocorrelation search, or validation tuning. Full details,
proofs, and a 30-model comparison are in the supplement.

\begin{table}[t]
\centering
\small
\setlength{\tabcolsep}{5pt}
\begin{tabular}{@{}lcc@{}}
\toprule
Configuration
& MSE $\downarrow$
& $\Delta$ vs.\ Full \\
\midrule
No PhaseOT
& \secondbest{$0.3757 \pm 0.0007$}
& $+3.8\%$ \\

Fixed Phase ($K{=}1$)
& $0.3790 \pm 0.0022$
& $+4.8\%$ \\

Nearest
& $0.3815 \pm 0.0040$
& $+5.4\%$ \\

Row Softmax
& $0.3771 \pm 0.0032$
& $+4.2\%$ \\

OT Uniform
& $0.3768 \pm 0.0010$
& $+4.1\%$ \\

Full PhaseOT
& \best{$0.3618 \pm 0.0005$}
& \text{---} \\
\bottomrule
\end{tabular}
\caption{Phase-resolution ablation on ETTh1 at prediction length 96.
Results are reported as mean $\pm$ standard deviation over three runs.
Row Softmax uses the same learned prior $\mathbf{b}$ as Full PhaseOT.
Best and second-best results are shown in \best{red} and
\secondbest{blue}.}
\label{tab:phase_resolution_ablation}
\end{table}

\begin{table}[t]
\centering
\footnotesize
\setlength{\tabcolsep}{4pt}
\begin{tabular}{lccccc}
\toprule
Configuration & Value & Slope & Curv. & Phase & MSE $\downarrow$ \\
\midrule
Full PhaseOT       & \checkmark & \checkmark & \checkmark & \checkmark & \best{0.2472} \\
w/o Value          &            & \checkmark & \checkmark & \checkmark & 0.2751 {\scriptsize(+11.3\%)} \\
w/o Slope          & \checkmark &            & \checkmark & \checkmark & 0.2486 {\scriptsize(+0.5\%)} \\
w/o Curvature      & \checkmark & \checkmark &            & \checkmark & 0.2488 {\scriptsize(+0.6\%)} \\
w/o Phase          & \checkmark & \checkmark & \checkmark &            & 0.2473 {\scriptsize(+0.05\%)} \\
\midrule
Value only         & \checkmark &            &            &            & 0.2539 {\scriptsize(+2.7\%)} \\
Slope only         &            & \checkmark &            &            & 0.2788 {\scriptsize(+12.8\%)} \\
Curvature only     &            &            & \checkmark &            & 0.2799 {\scriptsize(+13.2\%)} \\
Phase only         &            &            &            & \checkmark & 0.2783 {\scriptsize(+12.6\%)} \\
\bottomrule
\end{tabular}
\caption{Ablation of the structural-cost components in PhaseOT
(macro MSE over the eight datasets at $H=96$; runs separate from those
of Table~\ref{tab:full_results}).}
\label{tab:cost_ablation}
\end{table}

\begin{table}[t]
\centering
\footnotesize
\setlength{\tabcolsep}{4.5pt}
\resizebox{\columnwidth}{!}{
\begin{tabular}{l|c|cc|cc|cc}
\toprule
\multirow{2}{*}{\textbf{Dataset}}
& \textbf{PhaseOT}
& \multicolumn{2}{c|}{\textbf{MLP}}
& \multicolumn{2}{c|}{\textbf{Linear}}
& \multicolumn{2}{c}{\textbf{Transformer}} \\
\cline{3-8}
& \textbf{Full}
& P & NP
& P & NP
& P & NP \\
\midrule
ETTh1
& \best{0.3618}
& \secondbest{0.3788}
& 0.3793
& 0.3881
& 0.3851
& 0.3839
& 0.3791 \\

ETTh2
& \best{0.2735}
& 0.2894
& 0.2895
& \secondbest{0.2880}
& 0.2916
& 0.2915
& 0.2913 \\

ETTm1
& \best{0.2744}
& \secondbest{0.3070}
& 0.3146
& 0.3120
& 0.3338
& 0.3146
& 0.3167 \\

ETTm2
& \best{0.1664}
& \secondbest{0.1685}
& 0.1718
& 0.1708
& 0.1826
& 0.1771
& 0.1776 \\

\midrule
Average
& \best{0.2690}
& \secondbest{0.2859}
& 0.2888
& 0.2898
& 0.2983
& 0.2918
& 0.2912 \\
\bottomrule
\end{tabular}
}
\caption{Forecasting-head ablation on the ETT datasets for
$L=H=96$. P and NP denote heads with and without phase retrieval,
respectively. All entries report MSE.}
\label{tab:head_ablation}
\end{table}

\paragraph{Main Results.}
Table~\ref{tab:full_results} compares PhaseOT with nine baselines on
eight datasets and four horizons. PhaseOT achieves the best average
MSE on ETTh1, ETTh2, and ETTm1 and the second-best on Electricity. On ETTh1, its average MSE of $0.4054$ is
$3.5\%$ lower than TimeFilter's. On ETTh2, it reduces average MSE
from $0.3640$ (TimeFilter) to $0.3401$, a $6.6\%$ reduction, and has
the best MSE at every horizon. PhaseOT is also best in both average
metrics on ETTm1.

Compared with the explicitly cyclic CycleNet, PhaseOT obtains lower
average MSE on five datasets and lower average MAE on all eight.
It also outperforms RAFT in average MSE on seven datasets and in
average MAE on all eight. These gains are consistent with
resolving multiple phase hypotheses through structural optimal transport
rather than through a single cyclic representation or direct retrieval.

On ETTm2, PhaseOT achieves the best average MAE of $0.3126$ and ranks
third in MSE, only $0.0008$ behind GTR and $0.0027$ behind CycleNet.
On Weather and Solar, it achieves the best average MAE, while ranking
fifth and fourth in MSE, respectively. On Electricity, it ranks second
in both metrics. Traffic remains the main MSE limitation, although
PhaseOT ranks second in average MAE. The gap likely reflects the transport
posterior, which is shared across channels and thus imposes one offset
distribution on all 862 heterogeneous sensors.
Overall, PhaseOT achieves the best or second-best average MSE on four
datasets and average MAE on all eight.

\begin{figure*}[t]
\centering
\includegraphics[width=0.99\textwidth]
{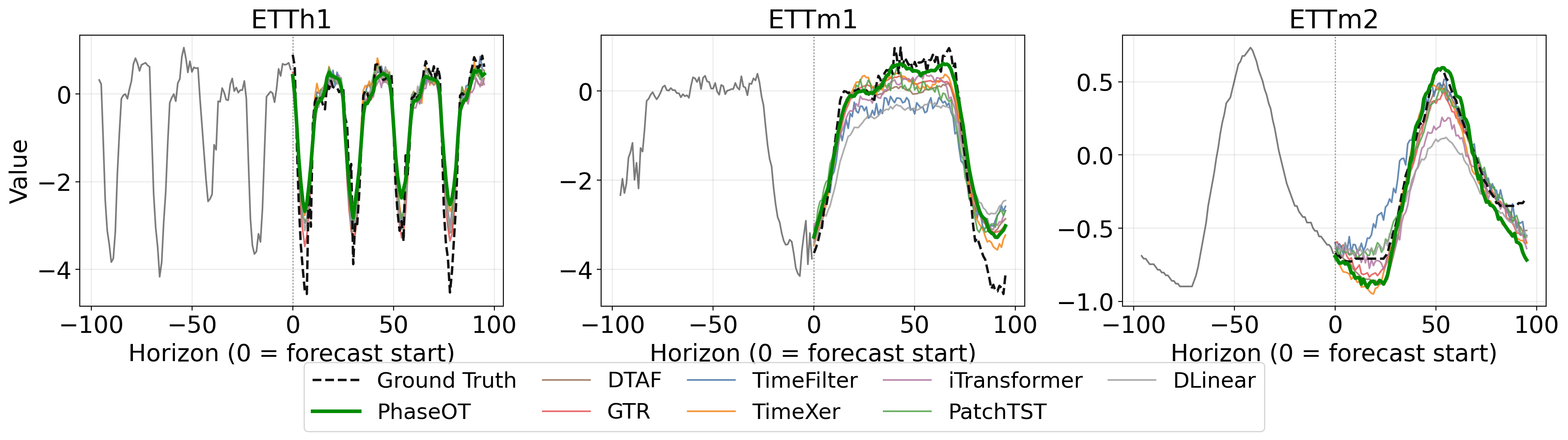}
\caption{Qualitative forecasts on ETTh1, ETTm1, and ETTm2 (gray:
input history; dashed black: ground truth; vertical line: forecast
origin). PhaseOT better preserves recurring phases, regime transitions,
and major turning points.}
\label{fig:forecast_visualization}
\end{figure*}

\paragraph{Phase-Resolution Ablation.}
Table~\ref{tab:phase_resolution_ablation} isolates the contribution of
phase-hypothesis resolution on ETTh1 at prediction length 96. Removing
the entire phase branch raises MSE from $0.3618$ to $0.3757$, a $3.8\%$
degradation. Fixed Phase ($K=1$) performs worse than the
phase-free backbone, indicating that a single predetermined cyclic
state may be unreliable under phase displacement. Nearest selection
produces the highest error. Row Softmax, which normalizes each
temporal state independently, is $4.2\%$ worse than Full PhaseOT and no better than the phase-free
backbone. OT Uniform, which keeps transport but uses a uniform
candidate marginal, performs similarly. In this setting, the gain
comes from transport and the learned prior together, not
from phase memory, multiple candidates, or either component alone.

\begin{figure}[t]
\centering
\includegraphics[width=0.92\columnwidth]{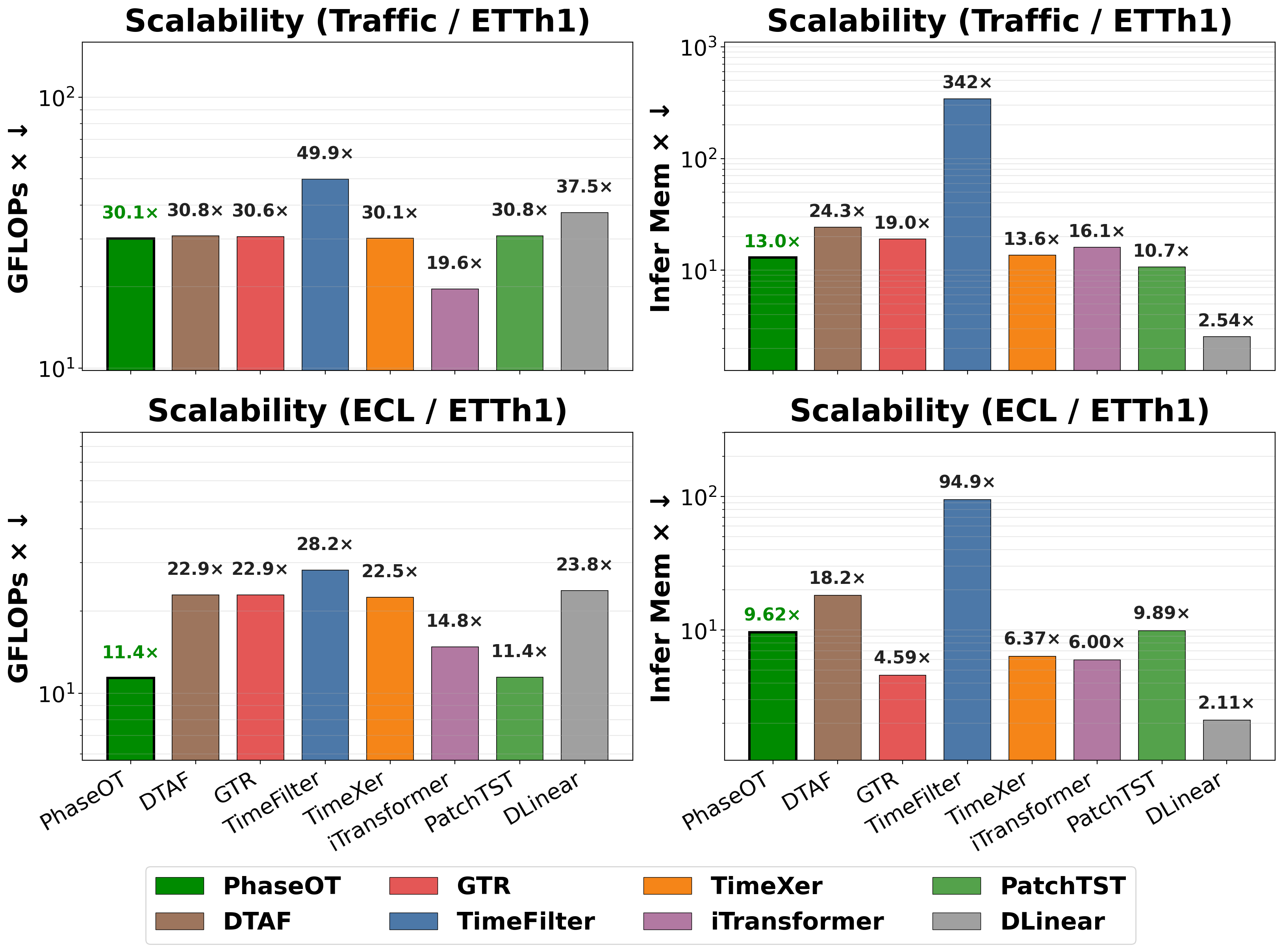}
\caption{Growth of inference GFLOPs and peak memory from ETTh1
($C=7$) to Electricity ($C=321$) and Traffic ($C=862$); lower
growth indicates better channel scalability.}
\label{fig:scalability}
\end{figure}

\paragraph{Structural-Cost Ablation.}
Table~\ref{tab:cost_ablation} evaluates the components of the
structural ground cost. Removing value produces the largest degradation,
increasing macro MSE from $0.2472$ to $0.2751$, while slope and
curvature provide smaller complementary gains. Removing the cyclic-offset
term changes performance only marginally, as expected: the term leaves
the transport plan unchanged, and candidates remain indexed by
neighboring cyclic positions, so phase information comes from
hypothesis construction and data-dependent structural matching.
Among single-component variants, value performs best but remains
inferior to the full cost.

\paragraph{Forecasting-Head Ablation.}
Table~\ref{tab:head_ablation} separates the contribution of PhaseOT
from that of the prediction head. The complete model achieves the
lowest MSE on every ETT dataset and averages $0.2690$, against
$0.2859$ for the strongest alternative, MLP with phase retrieval.
Phase retrieval improves the MLP head on all four datasets and the
linear head on three, but gives no average gain for the Transformer
head. Since every head variant remains inferior to the complete model,
the gains cannot be attributed to head capacity alone.

\paragraph{Qualitative Analysis.}
Figure~\ref{fig:forecast_visualization} compares forecasts on ETTh1,
ETTm1, and ETTm2. PhaseOT follows the dominant temporal structure more
closely than competing methods. On
ETTh1, it preserves repeated decline--rise cycles and aligns successive
extrema; on ETTm1, it better captures the recovery, plateau, and later
transition; and on ETTm2, it reproduces the main valley, peak, and decay
with improved phase consistency. The remaining errors occur mainly near
abrupt changes, where barycentric aggregation can smooth rare
transitions and attenuate extreme amplitudes when no retrieved
hypothesis provides a close structural match.

\paragraph{Channel Scalability.}
Figure~\ref{fig:scalability} reports how inference GFLOPs and peak
memory grow from ETTh1 ($C=7$) to Electricity ($C=321$) and Traffic
($C=862$); each bar is a ratio to the ETTh1 cost, not an absolute cost. On Electricity, PhaseOT requires
$11.4\times$ the GFLOPs and $9.62\times$ the memory used on ETTh1,
matching PatchTST in computation and remaining substantially below
DTAF and TimeFilter in memory. On Traffic, its GFLOPs and memory
ratios increase to $30.1\times$ and $13.0\times$, respectively,
compared with $49.9\times$ GFLOPs and $342\times$ memory for
TimeFilter. PhaseOT maintains controlled resource growth because retrieval and
transport scale linearly with channel count, while low-rank mixing
avoids dense $C\times C$ interactions.

\section{Limitations}
\label{sec:limitations}
PhaseOT shares one transport posterior across all channels, which cannot capture the sensor-specific timing of the 862 heterogeneous Traffic sensors; there, PhaseOT trails TimeFilter, RAFT, and iTransformer in average MSE. Barycentric fusion can also over-smooth abrupt regime changes (ETTm1 and ETTm2 in Fig.~\ref{fig:forecast_visualization}). PhaseOT is best suited to series with (i) a reliable timestamp and a correctly specified dominant cycle, (ii) phase displacement within the candidate window, and (iii) channels that share phase structure. Weakly periodic or multi-periodic series may need an adapted phase memory; on Weather and Solar, $P=24$ does not match the 144-step daily cycle of the 10-minute data, and PhaseOT ranks fifth and fourth in MSE, respectively. Channel-grouped transport, channel-conditioned memories, and mode-seeking resolution are directions for future work.


\section{Conclusion}
\label{sec:conclusion}
We presented PhaseOT, which represents multiple plausible phase
trajectories and resolves them through structural optimal transport.
Its transport plan supports barycentric phase aggregation and
confidence-controlled fusion, while low-rank channel mixing avoids dense
channel-dependency matrices. On eight benchmarks, PhaseOT achieves the best or second-best average
MAE on every dataset. Phase-resolution ablations
validate globally coupled transport and the learned phase prior, while
cost ablations identify value matching as the dominant cue, with slope
and curvature providing modest additional gains.

\section{Acknowledgments}
This work was supported by the Institute of Information \& Communications Technology Planning \& Evaluation (IITP) grant funded by the Korea government (MSIT) (No.~RS-2024-00443391, Korea-Japan Joint International Research on Deep Learning-based Autonomous Mobility Control Technology for Autonomous Mobile Robots).

\section{LLM Usage Statement}
Large language models (ChatGPT, OpenAI; Claude, Anthropic) were used for proofreading and minor edits during the review and camera-ready stages. The authors reviewed all generated content and take full responsibility for the manuscript.
\clearpage
\raggedbottom
\renewcommand{\dbltopfraction}{0.85}
\renewcommand{\dblfloatpagefraction}{0.8}
\renewcommand{\topfraction}{0.85}
\renewcommand{\textfraction}{0.1}
\setcounter{dbltopnumber}{3}

\section*{Supplementary Material}

\appendix

\section{Reproducibility and Experimental Setup}
\label{app:reproducibility}

This supplementary material provides the implementation,
optimization, numerical, and complexity details required to reproduce
the results reported in the main paper. The experiments follow the
unified TimeFilter evaluation protocol, while all PhaseOT-specific
components and hyperparameters are described explicitly below.


\subsection{Datasets and Splits}
\label{app:datasets}

We evaluate PhaseOT on eight widely used multivariate long-term
forecasting benchmarks: ETTh1, ETTh2, ETTm1, ETTm2, Weather,
Electricity, Traffic, and Solar-Energy. These datasets are commonly
used in modern long-term forecasting studies and benchmarking
frameworks
\citep{zhou2021informer,wu2023timesnet,wang2024tssurvey,
zeng2023dlinear,nie2023patchtst,liu2024itransformer,
hu2025timefilter}.

ETTh1, ETTh2, ETTm1, and ETTm2 belong to the Electricity Transformer
Temperature benchmark introduced with Informer
\citep{zhou2021informer}. The Weather dataset contains multivariate
meteorological measurements and is widely evaluated in general
time-series analysis benchmarks such as TimesNet
\citep{wu2023timesnet}. Electricity records the hourly electricity
consumption of multiple clients, Traffic contains hourly road-occupancy
measurements from a large sensor network, and Solar-Energy records
solar-power production from multiple plants. These datasets and their
standardized forecasting protocols are summarized in recent
large-scale time-series benchmarks
\citep{wu2023timesnet,wang2024tssurvey,hu2025timefilter}.

All datasets use chronological train--validation--test splits following
the unified TimeFilter protocol \citep{hu2025timefilter}. The default
input length is fixed to $L=96$, and the prediction horizon is selected
from
$H\in\{96,192,336,720\}$.

The value of $P$ is the length of the learnable global phase memory.
It is fixed before training from the sampling convention and is not
tuned on validation data. A window that starts at absolute time step
$q$ has cycle index $c=q\bmod P$ (Eq.~\ref{eq:app_cycle_from_index}).
For the hourly datasets, $P=24$ and $P=168$ span one day and one week,
and for the 15-minute ETTm data $P=96$ spans one day. For the 10-minute
Weather and Solar-Energy data, however, $P=24$ spans four hours rather
than the 144-step day. These are the two datasets on which PhaseOT has
its lowest MSE ranks (Table~\ref{tab:dataset_level_30_models}).

\subsection{Evaluation Metrics}
\label{app:metrics}

For a test set containing $N$ forecasting windows, we report mean
squared error (MSE) and mean absolute error (MAE):

\begin{equation}
\mathrm{MSE}
=
\frac{1}{NHC}
\sum_{i=1}^{N}
\sum_{h=1}^{H}
\sum_{c=1}^{C}
\left(
\widehat{Y}_{i,h,c}
-
Y_{i,h,c}
\right)^2,
\label{eq:app_mse}
\end{equation}

\begin{equation}
\mathrm{MAE}
=
\frac{1}{NHC}
\sum_{i=1}^{N}
\sum_{h=1}^{H}
\sum_{c=1}^{C}
\left|
\widehat{Y}_{i,h,c}
-
Y_{i,h,c}
\right|.
\label{eq:app_mae}
\end{equation}

Following the TimeFilter protocol, metrics are computed after the
inverse RevIN step (Eq.~\ref{eq:app_revin_inverse}) on the
dataset-standardized scale; the dataset-level standardization is not
inverted.

\begin{table*}[t]
\centering
\small
\setlength{\tabcolsep}{5pt}
\resizebox{0.96\textwidth}{!}{
\begin{tabular}{lccccc}
\toprule
Dataset
& Channels
& Train/Validation/Test
& Frequency
& Prediction Lengths
& Cycle Length $P$ \\
\midrule
ETTh1
& 7
& $(8545,2881,2881)$
& 1 hour
& $\{96,192,336,720\}$
& 24 \\

ETTh2
& 7
& $(8545,2881,2881)$
& 1 hour
& $\{96,192,336,720\}$
& 24 \\

ETTm1
& 7
& $(34465,11521,11521)$
& 15 minutes
& $\{96,192,336,720\}$
& 96 \\

ETTm2
& 7
& $(34465,11521,11521)$
& 15 minutes
& $\{96,192,336,720\}$
& 96 \\

Weather
& 21
& $(36792,5271,10540)$
& 10 minutes
& $\{96,192,336,720\}$
& 24 \\

Electricity
& 321
& $(18317,2633,5261)$
& 1 hour
& $\{96,192,336,720\}$
& 168 \\

Traffic
& 862
& $(12185,1757,3509)$
& 1 hour
& $\{96,192,336,720\}$
& 168 \\

Solar-Energy
& 137
& $(36601,5161,10417)$
& 10 minutes
& $\{96,192,336,720\}$
& 24 \\
\bottomrule
\end{tabular}
}
\caption{Dataset statistics. Dataset size denotes the number of time
points in the train, validation, and test splits. The cycle-memory
length $P$ is fixed before training and is not selected by FFT,
autocorrelation search, or validation tuning.}
\label{tab:app_datasets}
\end{table*}

\subsection{Hardware and Software}
\label{app:hardware}

All experiments are conducted on a single NVIDIA RTX A6000 GPU with
48\,GB memory. The implementation uses Python 3.10.18, PyTorch 2.11,
and CUDA 12.8. Automatic mixed precision is used only when enabled by
the corresponding training script; evaluation metrics are accumulated
in full precision.

\subsection{Training Protocol}
\label{app:training_protocol}

Every PhaseOT run uses the official chronological splits, input length
$L=96$, the four prediction horizons, and the TimeFilter evaluation
code. PhaseOT is optimized using AdamW with early stopping based on
validation MSE. The checkpoint with the lowest validation MSE is used
for test evaluation. Each reported PhaseOT result is averaged over
three independent runs.

Following the unified TimeFilter protocol, the batch size is 16 for
Electricity and Traffic and 32 for the remaining datasets. The maximum
number of epochs and initial learning rates are listed in
Table~\ref{tab:app_optimization}. No FFT, autocorrelation search, or
future observations are used to determine the cycle index or memory
length.

\begin{table}[t]
\centering
\small
\setlength{\tabcolsep}{4.5pt}
\begin{tabular}{lccc}
\toprule
Dataset
& Batch Size
& Learning Rate
& Max Epochs \\
\midrule
ETTm1       & 32 & $1\times10^{-4}$ & 10 \\
ETTm2       & 32 & $1\times10^{-4}$ & 10 \\
ETTh1       & 32 & $1\times10^{-4}$ & 10 \\
ETTh2       & 32 & $1\times10^{-4}$ & 10 \\
Weather     & 32 & $5\times10^{-4}$ & 10 \\
Electricity & 16 & $1\times10^{-3}$ & 15 \\
Traffic     & 16 & $1\times10^{-3}$ & 30 \\
Solar       & 32 & $5\times10^{-4}$ & 10 \\
\bottomrule
\end{tabular}
\caption{Optimization settings under the unified TimeFilter protocol.}
\label{tab:app_optimization}
\end{table}

\subsection{Default PhaseOT Hyperparameters}
\label{app:hyperparameters}

Unless otherwise stated, the reported configuration uses

\begin{equation}
L=96,
\qquad
r_p=3,
\qquad
K=2r_p+1=7,
\label{eq:app_phase_parameters}
\end{equation}

\begin{equation}
J=8,
\qquad
\varepsilon=0.15,
\qquad
r_c=\min(16,C),
\label{eq:app_transport_parameters}
\end{equation}

and

\begin{equation}
d_s=32,
\qquad
d_f=128,
\qquad
d_{\mathrm{ff}}=256,
\qquad
N_f=2.
\label{eq:app_model_parameters}
\end{equation}

The global memory refinement uses a depthwise one-dimensional
convolution with circular padding and kernel size three. The source
marginal is uniform, while the candidate marginal is predicted from the
input history and candidate trajectories.

\begin{table}[t]
\centering
\small
\setlength{\tabcolsep}{4pt}
\resizebox{0.98\columnwidth}{!}{
\begin{tabular}{lcccccccc}
\toprule
Dataset
& $P$
& $K$
& $d_s$
& $J$
& $\varepsilon$
& $r_c$
& $d_f$
& $N_f$ \\
\midrule
ETTh1       & 24  & 7 & 32 & 8 & 0.15 & 7  & 128 & 2 \\
ETTh2       & 24  & 7 & 32 & 8 & 0.15 & 7  & 128 & 2 \\
ETTm1       & 96  & 7 & 32 & 8 & 0.15 & 7  & 128 & 2 \\
ETTm2       & 96  & 7 & 32 & 8 & 0.15 & 7  & 128 & 2 \\
Weather     & 24  & 7 & 32 & 8 & 0.15 & 16 & 128 & 2 \\
Electricity & 168 & 7 & 32 & 8 & 0.15 & 16 & 128 & 2 \\
Traffic     & 168 & 7 & 32 & 8 & 0.15 & 16 & 128 & 2 \\
Solar       & 24  & 7 & 32 & 8 & 0.15 & 16 & 128 & 2 \\
\bottomrule
\end{tabular}
}
\caption{PhaseOT architectural hyperparameters used in the reported
experiments. Only $P$ and $r_c=\min(16,C)$ vary across datasets, and
neither is tuned on validation data.}
\label{tab:app_phaseot_hyperparameters}
\end{table}


\subsection{Baselines and Result Sources}
\label{app:baseline_reproduction}

We compare PhaseOT with a broad collection of forecasting models that
represent linear, convolutional, recurrent, frequency-domain,
patch-based, Transformer-based, state-space, periodic-memory, graph,
and retrieval-based forecasting paradigms. The complete model set
includes DLinear \citep{zeng2023dlinear}, PatchTST
\citep{nie2023patchtst}, TimesNet \citep{wu2023timesnet},
iTransformer \citep{liu2024itransformer}, TimeMixer
\citep{wang2024timemixer}, CycleNet \citep{lin2024cyclenet},
TimeXer \citep{wang2024timexer}, TimeFilter
\citep{hu2025timefilter}, RAFT \citep{han2025raft}, DTAF
\citep{lu2026dtaf}, and GTR \citep{cao2026gtr}.

We additionally include representative long-sequence Transformer
models, including Informer \citep{zhou2021informer}, Autoformer
\citep{wu2021autoformer}, and FEDformer \citep{zhou2022fedformer},
together with other competitive forecasting architectures reported in
the comprehensive benchmark of \citet{wang2024tssurvey}. This expanded
comparison covers MultiPatchFormer, PAttn, SCINet, TiDE, WPMixer,
SegRNN, MICN, MambaSimple, FreTS, Crossformer, LightTS, TSMixer,
Pyraformer, Transformer, and Reformer.

Results for GTR, RAFT, TimeXer, iTransformer, CycleNet, PatchTST, and
DLinear are taken from the full look-back-96 results of
\citet{cao2026gtr} (Table~7), and those for TimeFilter from
\citet{hu2025timefilter}; both sources use input length 96. PhaseOT,
DTAF, and the remaining baselines are run with official
implementations through the unified TimeFilter data pipeline, with
identical preprocessing, chronological splits, input length, horizons,
and metric code. For these runs, model selection uses validation
performance only, and no test-set statistic is used for hyperparameter
selection.

\section{Detailed PhaseOT Implementation}
\label{app:implementation}

\subsection{Notation and Tensor Shapes}
\label{app:notation}

Let

\begin{equation}
\mathbf{X}
\in
\mathbb{R}^{B\times L\times C},
\qquad
\mathbf{Y}
\in
\mathbb{R}^{B\times H\times C},
\label{eq:app_input_target}
\end{equation}

denote an input batch and its forecasting target. For sample $i$, the
cycle index

\begin{equation}
c_i\in\{0,\ldots,P-1\}
\label{eq:app_cycle_index}
\end{equation}

specifies the phase of the first observation in the input window. If
the window begins at absolute temporal index $q_i$, then

\begin{equation}
c_i=q_i\bmod P.
\label{eq:app_cycle_from_index}
\end{equation}

The main internal tensors are

\begin{equation}
\overline{\mathbf{X}}
\in
\mathbb{R}^{B\times L\times C},
\qquad
\mathbf{M}
\in
\mathbb{R}^{B\times L\times K\times C},
\label{eq:app_core_shapes_1}
\end{equation}

\begin{equation}
\mathbf{C},
\mathbf{P}^{*}
\in
\mathbb{R}^{B\times L\times K},
\qquad
\widetilde{\mathbf{M}}
\in
\mathbb{R}^{B\times L\times C}.
\label{eq:app_core_shapes_2}
\end{equation}

\subsection{Reversible Instance Normalization}
\label{app:revin}

We apply reversible instance normalization following \citet{kim2022revin}.

For every sample and channel, 

\begin{equation}
\mu_{i,c}
=
\frac{1}{L}
\sum_{t=1}^{L}
X_{i,t,c},
\label{eq:app_revin_mean}
\end{equation}

\begin{equation}
\sigma_{i,c}^{2}
=
\frac{1}{L}
\sum_{t=1}^{L}
\left(
X_{i,t,c}-\mu_{i,c}
\right)^2.
\label{eq:app_revin_variance}
\end{equation}

The normalized input is

\begin{equation}
\overline{X}_{i,t,c}
=
\frac{
X_{i,t,c}-\mu_{i,c}
}{
\sqrt{\sigma_{i,c}^{2}+\epsilon_{\mathrm{n}}}
}.
\label{eq:app_revin_normalization}
\end{equation}

The statistics are retained for inverse normalization:

\begin{equation}
\widehat{Y}_{i,h,c}
=
\widehat{Y}^{\mathrm{n}}_{i,h,c}
\sqrt{\sigma_{i,c}^{2}+\epsilon_{\mathrm{n}}}
+
\mu_{i,c}.
\label{eq:app_revin_inverse}
\end{equation}

\subsection{Global Phase Memory}
\label{app:phase_memory}

PhaseOT maintains a learnable memory

\begin{equation}
\mathbf{E}
=
[\mathbf{e}_0,\ldots,\mathbf{e}_{P-1}]
\in
\mathbb{R}^{P\times C}.
\label{eq:app_memory}
\end{equation}

The reported implementation initializes $\mathbf{E}$ with small random
values and learns it end-to-end. It is refined using a depthwise
temporal convolution:

\begin{equation}
\mathbf{E}^{\mathrm{ref}}
=
\operatorname{DWConv1D}_{\mathrm{circ}}(\mathbf{E})
+
\mathbf{E},
\label{eq:app_memory_refinement}
\end{equation}

where circular padding preserves continuity across the phase boundary.

\subsection{Phase-Hypothesis Retrieval}
\label{app:retrieval}

Let

\begin{equation}
\Delta_k\in\{-r_p,\ldots,r_p\},
\qquad
K=2r_p+1.
\label{eq:app_offset_set}
\end{equation}

The memory index for sample $i$, temporal location $t$, and candidate
$k$ is

\begin{equation}
q_{i,t,k}
=
(c_i+t-1+\Delta_k)\bmod P.
\label{eq:app_retrieval_index}
\end{equation}

The candidate tensor is

\begin{equation}
M_{i,t,k,:}
=
E^{\mathrm{ref}}_{q_{i,t,k},:}.
\label{eq:app_candidate_state}
\end{equation}

For $r_p=0$, this operation reduces to deterministic single-phase
retrieval.

\subsection{Structural Encoders and Temporal Derivatives}
\label{app:structural_encoders}

The local encoder and structural projection are implemented as a
single composed mapping:

\begin{equation}
\mathbf{Z}_{x}
=
(\phi_x\circ\phi_{\mathrm{loc}})
(\overline{\mathbf{X}})
\in
\mathbb{R}^{B\times L\times d_s}.
\label{eq:app_local_encoding}
\end{equation}

The candidate tensor is projected by

\begin{equation}
\mathbf{Z}_{m}
=
\phi_m(\mathbf{M})
\in
\mathbb{R}^{B\times L\times K\times d_s}.
\label{eq:app_candidate_encoding}
\end{equation}

First-order differences are

\begin{equation}
\nabla Z_{x,i,t,:}
=
Z_{x,i,t,:}-Z_{x,i,t-1,:},
\label{eq:app_first_difference_x}
\end{equation}

\begin{equation}
\nabla Z_{m,i,t,k,:}
=
Z_{m,i,t,k,:}-Z_{m,i,t-1,k,:}.
\label{eq:app_first_difference_m}
\end{equation}

Second-order differences are

\begin{equation}
\nabla^{2}Z_{x,i,t,:}
=
\nabla Z_{x,i,t,:}
-
\nabla Z_{x,i,t-1,:},
\label{eq:app_second_difference_x}
\end{equation}

\begin{equation}
\nabla^{2}Z_{m,i,t,k,:}
=
\nabla Z_{m,i,t,k,:}
-
\nabla Z_{m,i,t-1,k,:}.
\label{eq:app_second_difference_m}
\end{equation}

Unavailable boundary differences are set to zero.

\subsection{Structural Cost}
\label{app:structural_cost}

Circular phase distance is

\begin{equation}
d_{\mathrm{cyc}}(p,q)
=
\min
\left(
|p-q|,
P-|p-q|
\right).
\label{eq:app_circular_distance}
\end{equation}

The positive normalized structural weights are

\begin{equation}
\lambda_j
=
\frac{
\operatorname{Softplus}(\rho_j)
}{
\sum_{\ell\in\{v,s,c,p\}}
\operatorname{Softplus}(\rho_\ell)
},
\qquad
j\in\{v,s,c,p\}.
\label{eq:app_cost_weights}
\end{equation}

The component costs are

\begin{equation}
C^{v}_{i,t,k}
=
\frac{1}{d_s}
\norm{
Z_{x,i,t,:}
-
Z_{m,i,t,k,:}
}_{2}^{2},
\label{eq:app_value_cost}
\end{equation}

\begin{equation}
C^{s}_{i,t,k}
=
\frac{1}{d_s}
\norm{
\nabla Z_{x,i,t,:}
-
\nabla Z_{m,i,t,k,:}
}_{2}^{2},
\label{eq:app_slope_cost}
\end{equation}

\begin{equation}
C^{c}_{i,t,k}
=
\frac{1}{d_s}
\norm{
\nabla^{2}Z_{x,i,t,:}
-
\nabla^{2}Z_{m,i,t,k,:}
}_{2}^{2},
\label{eq:app_curvature_cost}
\end{equation}

\begin{equation}
C^{p}_{i,t,k}
=
\left(
\frac{
d_{\mathrm{cyc}}(0,\Delta_k\bmod P)
}{
P
}
\right)^2.
\label{eq:app_phase_cost}
\end{equation}

The complete ground cost is

\begin{equation}
C_{i,t,k}
=
\lambda_v C^{v}_{i,t,k}
+
\lambda_s C^{s}_{i,t,k}
+
\lambda_c C^{c}_{i,t,k}
+
\lambda_p C^{p}_{i,t,k}.
\label{eq:app_complete_cost}
\end{equation}

\subsection{History-Conditioned Candidate Prior}
\label{app:candidate_prior}

The local history summary is

\begin{equation}
\overline{\mathbf{z}}_{x,i}
=
\frac{1}{L}
\sum_{t=1}^{L}
Z_{x,i,t,:},
\label{eq:app_local_summary}
\end{equation}

and the candidate summary is

\begin{equation}
\overline{\mathbf{z}}_{m,i,k}
=
\frac{1}{L}
\sum_{t=1}^{L}
Z_{m,i,t,k,:}.
\label{eq:app_candidate_summary}
\end{equation}

The candidate score is

\begin{equation}
\begin{aligned}
r_{i,k}
=
g_{\omega}
\Big(
\operatorname{Concat}
[
&\overline{\mathbf{z}}_{x,i},
\overline{\mathbf{z}}_{m,i,k},
\\
&\overline{\mathbf{z}}_{x,i}
-
\overline{\mathbf{z}}_{m,i,k},
\overline{\mathbf{z}}_{x,i}
\odot
\overline{\mathbf{z}}_{m,i,k}
]
\Big).
\end{aligned}
\label{eq:app_candidate_score}
\end{equation}

The target marginal is

\begin{equation}
b_{i,k}
=
\operatorname{Softmax}_{k}(r_{i,k}),
\label{eq:app_target_marginal}
\end{equation}

while the source marginal is uniform:

\begin{equation}
a_{i,t}=\frac{1}{L}.
\label{eq:app_source_marginal}
\end{equation}

\section{Log-Domain Sinkhorn Solver}
\label{app:sinkhorn}

We solve the entropy-regularized transport problem using log-domain Sinkhorn iterations \citep{cuturi2013sinkhorn,peyre2019computational}.

For each sample, PhaseOT solves

\begin{equation}
\begin{aligned}
\mathbf{P}^{*}
=
\underset{
\mathbf{P}\in\Pi(\mathbf{a},\mathbf{b})
}{
\arg\min
}
\;&
\langle\mathbf{P},\mathbf{C}\rangle
\\
&+
\varepsilon
\sum_{t=1}^{L}
\sum_{k=1}^{K}
P_{t,k}
(\log P_{t,k}-1),
\end{aligned}
\label{eq:app_ot_objective}
\end{equation}

where

\begin{equation}
\Pi(\mathbf{a},\mathbf{b})
=
\left\{
\mathbf{P}\geq0
\mid
\mathbf{P}\mathbf{1}_{K}=\mathbf{a},
\;
\mathbf{P}^{\top}\mathbf{1}_{L}=\mathbf{b}
\right\}.
\label{eq:app_transport_polytope}
\end{equation}

Let $\mathbf{f}\in\mathbb{R}^{L}$ and
$\mathbf{g}\in\mathbb{R}^{K}$ denote the dual potentials. The stable
updates are

\begin{equation}
f_t
=
\varepsilon\log a_t
-
\varepsilon
\operatorname{LSE}_{k}
\left(
\frac{g_k-C_{t,k}}{\varepsilon}
\right),
\label{eq:app_sinkhorn_f}
\end{equation}

\begin{equation}
g_k
=
\varepsilon\log b_k
-
\varepsilon
\operatorname{LSE}_{t}
\left(
\frac{f_t-C_{t,k}}{\varepsilon}
\right).
\label{eq:app_sinkhorn_g}
\end{equation}

After $J$ iterations,

\begin{equation}
P_{t,k}^{*}
=
\exp
\left(
\frac{
f_t+g_k-C_{t,k}
}{
\varepsilon
}
\right).
\label{eq:app_transport_plan}
\end{equation}

\paragraph{Row posterior and the offset term.}
Up to $\epsilon_{\pi}$, row-normalizing Eq.~(\ref{eq:app_transport_plan})
cancels $f_t$:
\begin{equation}
\pi_{t,k}
=
\frac{\exp\bigl((g_k-C_{t,k})/\varepsilon\bigr)}
{\sum_{j=1}^{K}\exp\bigl((g_j-C_{t,j})/\varepsilon\bigr)}.
\label{eq:app_row_posterior}
\end{equation}
The prior $\mathbf{b}$ therefore reaches each temporal state only
through the window-level potential $g_k$, which enforces
$\sum_t P_{t,k}=b_k$. The Row Softmax variant in the main paper instead
applies the same prior at each temporal state independently.

The offset cost in Eq.~(\ref{eq:app_phase_cost}) depends only on the
candidate, $C^{p}_{t,k}=c_k$, so every feasible plan satisfies
$\sum_{t,k}P_{t,k}\lambda_p c_k=\lambda_p\sum_k b_k c_k$.
This term is constant on $\Pi(\mathbf{a},\mathbf{b})$ and is absorbed
by $g_k$, so at convergence the offset term leaves $\mathbf{P}^{*}$
unchanged. It still affects the model in two ways: $\rho_p$ enters the
normalizer of $\lambda_v,\lambda_s,\lambda_c$ in
Eq.~(\ref{eq:app_cost_weights}), and $C^{p}$ contributes to the expected
cost $e_{i,t}$ that drives the confidence in
Eq.~(\ref{eq:app_confidence}). If the cost depends only on $k$, as in
the phase-only ablation, the plan reduces to
$\mathbf{a}\mathbf{b}^{\top}$ and the posterior equals the prior.

\begin{algorithm}[t]
\caption{Log-Domain Sinkhorn Transport}
\label{alg:app_sinkhorn}
\begin{algorithmic}[1]
\REQUIRE Cost $\mathbf{C}$, marginals $\mathbf{a},\mathbf{b}$,
entropy coefficient $\varepsilon$, iterations $J$
\ENSURE Transport plan $\mathbf{P}$
\STATE $\log\mathbf{a}\leftarrow\log(\mathbf{a}+\epsilon)$
\STATE $\log\mathbf{b}\leftarrow\log(\mathbf{b}+\epsilon)$
\STATE $\mathbf{f}\leftarrow\mathbf{0}_{L}$
\STATE $\mathbf{g}\leftarrow\mathbf{0}_{K}$
\FOR{$j=1$ to $J$}
\STATE
$\mathbf{f}\leftarrow
\varepsilon\log\mathbf{a}
-
\varepsilon\operatorname{LogSumExp}_{k}
((\mathbf{g}-\mathbf{C})/\varepsilon)$
\STATE
$\mathbf{g}\leftarrow
\varepsilon\log\mathbf{b}
-
\varepsilon\operatorname{LogSumExp}_{t}
((\mathbf{f}-\mathbf{C})/\varepsilon)$
\ENDFOR
\STATE
$\log\mathbf{P}\leftarrow
(\mathbf{f}\mathbf{1}_{K}^{\top}
+
\mathbf{1}_{L}\mathbf{g}^{\top}
-
\mathbf{C})/\varepsilon$
\STATE $\mathbf{P}\leftarrow\exp(\log\mathbf{P})$
\RETURN $\mathbf{P}$
\end{algorithmic}
\end{algorithm}

All operations are differentiable, so gradients propagate through the
unrolled Sinkhorn iterations to the structural encoders, global memory,
candidate-prior network, and structural-cost weights.

\section{Barycentric Resolution and Confidence}
\label{app:resolution}

Because every row of $\mathbf{P}^{*}$ sums to $1/L$, the
time-dependent phase posterior is

\begin{equation}
\pi_{i,t,k}
=
\frac{
P^{*}_{i,t,k}
}{
\sum_{j=1}^{K}
P^{*}_{i,t,j}
+
\epsilon_{\pi}
}.
\label{eq:app_phase_posterior}
\end{equation}

The resolved phase state is

\begin{equation}
\widetilde{M}_{i,t,:}
=
\sum_{k=1}^{K}
\pi_{i,t,k}
M_{i,t,k,:}.
\label{eq:app_barycenter}
\end{equation}

Expected structural mismatch is

\begin{equation}
e_{i,t}
=
\sum_{k=1}^{K}
\pi_{i,t,k}
C_{i,t,k},
\label{eq:app_expected_cost}
\end{equation}

and normalized entropy is

\begin{equation}
h_{i,t}
=
-
\frac{
\sum_{k=1}^{K}
\pi_{i,t,k}
\log(\pi_{i,t,k}+\epsilon_h)
}{
\log K
}.
\label{eq:app_entropy}
\end{equation}

For $K=1$, we define $h_{i,t}=0$. The detached sample-wise cost scale is

\begin{equation}
s_i
=
\operatorname{StopGrad}
\left(
\frac{1}{L}
\sum_{t=1}^{L}
e_{i,t}
\right).
\label{eq:app_cost_scale}
\end{equation}

The confidence is

\begin{equation}
\gamma_{i,t}
=
\exp
\left(
-\frac{e_{i,t}}{s_i+\epsilon_s}
\right)
(1-h_{i,t}).
\label{eq:app_confidence}
\end{equation}

\section{Confidence-Controlled Fusion and Forecasting}
\label{app:fusion}

The interaction features are

\begin{equation}
\begin{aligned}
F_{i,t,:}
=
\operatorname{Concat}
[
&\overline{X}_{i,t,:},
\widetilde{M}_{i,t,:},
\\
&\overline{X}_{i,t,:}
-
\widetilde{M}_{i,t,:},
\overline{X}_{i,t,:}
\odot
\widetilde{M}_{i,t,:}
].
\end{aligned}
\label{eq:app_interaction_features}
\end{equation}

To preserve linear channel scaling, the interaction network uses a
fixed-width bottleneck rather than a dense $4C\times C$ transformation:

\begin{equation}
\mathbf{U}
=
\mathbf{W}_{\mathrm{int,up}}
\sigma
\left(
\mathbf{W}_{\mathrm{int,down}}
\mathbf{F}
\right),
\label{eq:app_interaction_network}
\end{equation}

where the bottleneck width is fixed and does not grow with $C$. The
channel gate is

\begin{equation}
\mathbf{G}
=
\operatorname{Sigmoid}
(g_{\mathrm{gate}}(\mathbf{F}))
\in
[0,1]^{B\times L\times C}.
\label{eq:app_channel_gate}
\end{equation}

The low-rank channel correction is

\begin{equation}
\mathbf{Q}
=
\mathbf{U}
\mathbf{W}_{\mathrm{down}}^{\top},
\qquad
\mathbf{W}_{\mathrm{down}}
\in
\mathbb{R}^{r_c\times C},
\label{eq:app_low_rank_down}
\end{equation}

\begin{equation}
\mathbf{U}^{c}
=
\operatorname{GELU}(\mathbf{Q})
\mathbf{W}_{\mathrm{up}}^{\top},
\qquad
\mathbf{W}_{\mathrm{up}}
\in
\mathbb{R}^{C\times r_c}.
\label{eq:app_low_rank_up}
\end{equation}

The fused history is

\begin{equation}
\mathbf{H}
=
\overline{\mathbf{X}}
+
\tanh(\alpha)
\boldsymbol{\Gamma}
\odot
\mathbf{G}
\odot
\left(
\mathbf{U}
+
\beta\mathbf{U}^{c}
\right),
\label{eq:app_fused_history}
\end{equation}

where $\boldsymbol{\Gamma}$ broadcasts $\gamma_{i,t}$ over channels.
The scalar $\alpha$ is initialized near zero, so training begins close
to the identity mapping.

The fused history is transposed to
$\mathbf{H}^{\top}\in\mathbb{R}^{B\times C\times L}$ and passed
through a channel-shared forecasting head:

\begin{equation}
\mathbf{R}^{(0)}
=
\mathbf{H}^{\top}\mathbf{W}_{\mathrm{in}}
+
\mathbf{b}_{\mathrm{in}},
\qquad
\mathbf{W}_{\mathrm{in}}
\in
\mathbb{R}^{L\times d_f}.
\label{eq:app_forecast_input}
\end{equation}

For block $\ell$,

\begin{equation}
\begin{aligned}
\mathbf{A}^{(\ell)}
&=
\mathbf{W}^{(\ell)}_{1}
\operatorname{LayerNorm}
(\mathbf{R}^{(\ell)})
+
\mathbf{b}^{(\ell)}_{1},
\\
\mathbf{R}^{(\ell+1)}
&=
\mathbf{R}^{(\ell)}
+
\mathbf{W}^{(\ell)}_{2}
\operatorname{GELU}
(\mathbf{A}^{(\ell)})
+
\mathbf{b}^{(\ell)}_{2}.
\end{aligned}
\label{eq:app_forecast_block}
\end{equation}

The main forecast is

\begin{equation}
\widehat{\mathbf{Y}}_{\mathrm{main}}^{\top}
=
\mathbf{R}^{(N_f)}
\mathbf{W}_{\mathrm{out}}
+
\mathbf{b}_{\mathrm{out}},
\qquad
\mathbf{W}_{\mathrm{out}}
\in
\mathbb{R}^{d_f\times H}.
\label{eq:app_main_forecast}
\end{equation}

The direct temporal skip is

\begin{equation}
\widehat{\mathbf{Y}}_{\mathrm{skip}}^{\top}
=
\overline{\mathbf{X}}^{\top}
\mathbf{W}_{\mathrm{skip}},
\qquad
\mathbf{W}_{\mathrm{skip}}
\in
\mathbb{R}^{L\times H}.
\label{eq:app_skip_forecast}
\end{equation}

The normalized prediction is

\begin{equation}
\widehat{\mathbf{Y}}^{\mathrm{n}}
=
\widehat{\mathbf{Y}}_{\mathrm{main}}
+
\widehat{\mathbf{Y}}_{\mathrm{skip}}.
\label{eq:app_normalized_output}
\end{equation}

Finally, Eq.~(\ref{eq:app_revin_inverse}) restores the original scale.

\section{End-to-End Algorithms}
\label{app:algorithms}

\begin{algorithm}[t]
\caption{End-to-End PhaseOT Forward Pass}
\label{alg:app_forward}
\begin{algorithmic}[1]
\REQUIRE Input $\mathbf{X}$, cycle indices $\mathbf{c}$,
memory $\mathbf{E}$
\ENSURE Forecast $\widehat{\mathbf{Y}}$ and transport statistics
\STATE Compute RevIN statistics and normalize $\mathbf{X}$
\STATE Refine $\mathbf{E}$ using circular depthwise convolution
\STATE Construct offsets $\{-r_p,\ldots,r_p\}$
\STATE Retrieve $K$ phase candidates for every temporal position
\STATE Encode local history and candidate trajectories
\STATE Compute value, slope, curvature, and relative-phase costs
\STATE Predict candidate marginal $\mathbf{b}$
\STATE Set source marginal $\mathbf{a}=L^{-1}\mathbf{1}_{L}$
\STATE Compute $\mathbf{P}^{*}$ using Algorithm~\ref{alg:app_sinkhorn}
\STATE Row-normalize $\mathbf{P}^{*}$ to obtain $\boldsymbol{\pi}$
\STATE Compute barycentric phase state $\widetilde{\mathbf{M}}$
\STATE Compute expected cost $\mathbf{e}$ and entropy $\mathbf{h}$
\STATE Compute confidence $\boldsymbol{\gamma}$
\STATE Construct interaction features $\mathbf{F}$
\STATE Compute local update, channel gate, and low-rank correction
\STATE Fuse local and global phase representations
\STATE Compute main forecast and direct temporal skip
\STATE Apply inverse RevIN
\RETURN
$\widehat{\mathbf{Y}},
\mathbf{P}^{*},
\boldsymbol{\pi},
\mathbf{e},
\mathbf{h},
\boldsymbol{\gamma}$
\end{algorithmic}
\end{algorithm}

\begin{algorithm}[t]
\caption{End-to-End PhaseOT Training}
\label{alg:app_training}
\begin{algorithmic}[1]
\REQUIRE Training set $\mathcal{D}$, model parameters $\Theta$,
maximum epochs $E_{\max}$
\ENSURE Best validation checkpoint
\FOR{$e=1$ to $E_{\max}$}
\FOR{each mini-batch $(\mathbf{X},\mathbf{Y},\mathbf{c})$}
\STATE Run Algorithm~\ref{alg:app_forward}
\STATE Compute prediction loss using Eq.~(\ref{eq:app_prediction_loss})
\STATE Compute $\mathcal{L}_{\mathrm{sm}}$, $\mathcal{L}_{\mathrm{cyc}}$, and $\mathcal{L}_{\mathrm{orth}}$
\STATE Form total loss using Eq.~(\ref{eq:app_total_loss})
\STATE Reset gradients
\STATE Back-propagate through the complete model
\STATE Clip the gradient norm when enabled
\STATE Update $\Theta$ using AdamW
\ENDFOR
\STATE Evaluate validation MSE
\STATE Save the checkpoint if validation MSE improves
\STATE Stop when validation MSE does not improve within the patience
window
\ENDFOR
\RETURN Checkpoint with the lowest validation MSE
\end{algorithmic}
\end{algorithm}

\section{Training Objective}
\label{app:objective}

The direct multi-step prediction loss is

\begin{equation}
\mathcal{L}_{\mathrm{pred}}
=
\frac{1}{BHC}
\sum_{i=1}^{B}
\sum_{h=1}^{H}
\sum_{c=1}^{C}
\left(
Y_{i,h,c}
-
\widehat{Y}_{i,h,c}
\right)^2.
\label{eq:app_prediction_loss}
\end{equation}

Memory smoothness is

\begin{equation}
\mathcal{L}_{\mathrm{sm}}
=
\frac{1}{PC}
\sum_{p=0}^{P-1}
\norm{
\mathbf{E}_{(p+1)\bmod P,:}
-
\mathbf{E}_{p,:}
}_{2}^{2}.
\label{eq:app_smoothness_loss}
\end{equation}

Cycle-boundary continuity is

\begin{equation}
\mathcal{L}_{\mathrm{cyc}}
=
\frac{1}{C}
\norm{
\mathbf{E}_{P-1,:}
-
\mathbf{E}_{0,:}
}_{2}^{2}.
\label{eq:app_cycle_loss}
\end{equation}

Because $\mathcal{L}_{\mathrm{sm}}$ is cyclic, its $p=P-1$ term already
penalizes the boundary pair $(P-1,0)$. $\mathcal{L}_{\mathrm{cyc}}$
therefore adds no new constraint; it only increases the weight of that
pair. We keep it because all reported runs were trained with it.

Orthogonality regularization promotes orthonormality of the
rows of $\mathbf{W}_{\mathrm{down}}$ and the columns of
$\mathbf{W}_{\mathrm{up}}$:

\begin{equation}
\begin{aligned}
\mathcal{L}_{\mathrm{orth}}
={}&
\left\|
\mathbf{W}_{\mathrm{down}}
\mathbf{W}_{\mathrm{down}}^{\top}
-
\mathbf{I}_{r_c}
\right\|_F^2
\\
&+
\left\|
\mathbf{W}_{\mathrm{up}}^{\top}
\mathbf{W}_{\mathrm{up}}
-
\mathbf{I}_{r_c}
\right\|_F^2.
\end{aligned}
\label{eq:app_orthogonality_loss}
\end{equation}

The reported objective is

\begin{equation}
\begin{aligned}
\mathcal{L}
=
\mathcal{L}_{\mathrm{pred}}
+
\eta\bigl(
&\lambda_{\mathrm{sm}}\mathcal{L}_{\mathrm{sm}}
+
\lambda_{\mathrm{cyc}}\mathcal{L}_{\mathrm{cyc}}
\\
&+
\lambda_{\mathrm{orth}}\mathcal{L}_{\mathrm{orth}}
\bigr),
\end{aligned}
\label{eq:app_total_loss}
\end{equation}

with $\eta=0.05$, $\lambda_{\mathrm{sm}}=\lambda_{\mathrm{cyc}}=10^{-3}$,
and $\lambda_{\mathrm{orth}}=10^{-4}$. All three regularizers are active
in every reported run. No posterior-entropy, posterior-smoothness,
candidate-balance, or autocorrelation-based period-selection loss is
used.

\section{Theoretical Properties}
\label{app:theory}

\subsection{Unique Entropic Transport Plan}

\begin{theorem}[Existence and uniqueness]
\label{thm:app_unique}
Let $\mathbf{a}\in\Delta^{L}$ and
$\mathbf{b}\in\Delta^{K}$ have strictly positive entries, let
$\mathbf{C}\in\mathbb{R}^{L\times K}$ be finite, and let
$\varepsilon>0$. Then the entropic transport problem in
Eq.~(\ref{eq:app_ot_objective}) has a unique solution.
\end{theorem}

\begin{proof}
The transport polytope is nonempty because
$\mathbf{a}\mathbf{b}^{\top}$ satisfies both marginal constraints. It
is closed and bounded and is therefore compact. The objective is
continuous, so a minimizer exists. The entropic term is strictly convex
over the relative interior of the transport polytope. Adding the linear
transport cost preserves strict convexity, which implies uniqueness.
\end{proof}

\subsection{Minimum-Risk Barycentric Resolution}

\begin{theorem}[Barycentric minimum risk]
\label{thm:app_barycentric}
For candidate states
$\mathbf{m}_{1},\ldots,\mathbf{m}_{K}\in\mathbb{R}^{C}$
and posterior $\boldsymbol{\pi}\in\Delta^{K}$, the barycenter

\begin{equation}
\widetilde{\mathbf{m}}
=
\sum_{k=1}^{K}
\pi_k\mathbf{m}_k
\label{eq:app_theory_barycenter}
\end{equation}

is the unique minimizer of

\begin{equation}
\mathcal{J}(\mathbf{z})
=
\sum_{k=1}^{K}
\pi_k
\norm{
\mathbf{z}-\mathbf{m}_k
}_{2}^{2}.
\label{eq:app_barycentric_risk}
\end{equation}
\end{theorem}

\begin{proof}
Expanding the objective yields a quadratic function with gradient

\begin{equation}
\nabla_{\mathbf{z}}\mathcal{J}(\mathbf{z})
=
2\mathbf{z}
-
2\sum_{k=1}^{K}
\pi_k\mathbf{m}_k.
\label{eq:app_barycentric_gradient}
\end{equation}

The unique stationary point is the barycenter, and the Hessian is
$2\mathbf{I}\succ0$.
\end{proof}

\subsection{Bounded Confidence-Controlled Correction}

\begin{proposition}[Bounded confidence]
\label{prop:app_confidence}
For $e_t\geq0$, $s>0$, and $h_t\in[0,1]$,

\begin{equation}
\gamma_t
=
\exp(-e_t/s)(1-h_t)
\label{eq:app_theory_confidence}
\end{equation}

satisfies $0\leq\gamma_t\leq1$ and is non-increasing in both expected
cost and posterior entropy.
\end{proposition}

\begin{proof}
The exponential factor lies in $(0,1]$, while
$1-h_t\in[0,1]$. Their product therefore lies in $[0,1]$. Direct
differentiation gives

\begin{equation}
\frac{\partial\gamma_t}{\partial e_t}
=
-\frac{1}{s}
\exp(-e_t/s)(1-h_t)
\leq0,
\label{eq:app_confidence_derivative_cost}
\end{equation}

\begin{equation}
\frac{\partial\gamma_t}{\partial h_t}
=
-\exp(-e_t/s)
<0.
\label{eq:app_confidence_derivative_entropy}
\end{equation}
\end{proof}

\begin{proposition}[Safe residual fallback]
\label{prop:app_safe_fusion}
Let

\begin{equation}
\mathbf{D}_{t}
=
\tanh(\alpha)
\gamma_t
\mathbf{G}_{t}
\odot
\mathbf{V}_{t},
\label{eq:app_phase_update}
\end{equation}

where $\mathbf{G}_{t}\in[0,1]^C$. Then

\begin{equation}
\norm{\mathbf{D}_{t}}_{2}
\leq
\norm{\mathbf{V}_{t}}_{2}.
\label{eq:app_safe_bound}
\end{equation}

If $\gamma_t=0$, the fused state equals the normalized local history.
\end{proposition}

\begin{proof}
Every multiplicative factor applied elementwise to
$\mathbf{V}_{t}$ has magnitude at most one. The result follows by
summing the squared componentwise inequalities.
\end{proof}

\section{Complexity Derivation}
\label{app:complexity}

Let $B$ be the batch size, $L$ the look-back length, $H$ the
forecasting horizon, $C$ the number of channels, $P$ the memory length,
$K$ the number of candidates, $d_s$ the structural dimension, $J$ the
number of Sinkhorn iterations, and $r_c$ the low-rank channel width.

Candidate retrieval requires

\begin{equation}
\mathcal{O}(BLKC)
\label{eq:app_complexity_retrieval}
\end{equation}

operations. Structural projection and matching require

\begin{equation}
\mathcal{O}(BLKCd_s),
\label{eq:app_complexity_structural}
\end{equation}

while $J$ Sinkhorn iterations require

\begin{equation}
\mathcal{O}(BJLK).
\label{eq:app_complexity_sinkhorn}
\end{equation}

Barycentric resolution requires

\begin{equation}
\mathcal{O}(BLKC),
\label{eq:app_complexity_barycentric}
\end{equation}

and low-rank channel mixing requires

\begin{equation}
\mathcal{O}(BLCr_c).
\label{eq:app_complexity_low_rank}
\end{equation}

Ignoring the batch dimension, the PhaseOT-specific branch has total
complexity

\begin{equation}
\mathcal{O}
\left(
LKC
+
LKCd_s
+
JLK
+
LCr_c
\right).
\label{eq:app_complexity_total}
\end{equation}

For fixed $K$, $d_s$, $J$, and $r_c$, this expression is linear in both
$L$ and $C$.

The largest PhaseOT-specific activations are

\begin{equation}
\mathbf{M}
\in
\mathbb{R}^{B\times L\times K\times C},
\qquad
\mathbf{Z}_{m}
\in
\mathbb{R}^{B\times L\times K\times d_s},
\label{eq:app_memory_tensors}
\end{equation}

and

\begin{equation}
\mathbf{P}^{*}
\in
\mathbb{R}^{B\times L\times K}.
\label{eq:app_transport_memory}
\end{equation}

Thus, the phase branch has memory complexity

\begin{equation}
\mathcal{O}
\left(
BLK(C+d_s)
\right),
\label{eq:app_memory_complexity}
\end{equation}

and avoids both an $L\times L$ temporal attention matrix and a
$C\times C$ dense channel-interaction matrix.

The low-rank channel module contains

\begin{equation}
2Cr_c
\label{eq:app_low_rank_parameters}
\end{equation}

parameters, compared with $C^2$ parameters for a dense channel
transformation. For Traffic, where $C=862$ and $r_c=16$,

\begin{equation}
\frac{C^2}{2Cr_c}
=
\frac{862}{32}
\approx
26.94.
\label{eq:app_traffic_reduction}
\end{equation}

Therefore, the low-rank factorization reduces the corresponding
channel-transformation parameter count by approximately $26.94\times$.

\section{Additional Experimental Results}
\label{app:additional_results}

This section complements the main paper with an expanded evaluation of
30 forecasting models, including PhaseOT and 29 baselines. We provide
dataset-level comparisons, sensitivity analysis with respect to the
lookback length, horizon-wise performance trends, accuracy--efficiency
analysis, structural-cost ablations, and qualitative forecasting
examples. Unless stated otherwise, all quantitative results use the
same chronological data splits, input length $L=96$, prediction
horizons $H\in\{96,192,336,720\}$, and MSE and MAE on the
dataset-standardized scale (Eqs.~\ref{eq:app_mse} and~\ref{eq:app_mae}).
Entries taken from the literature are listed in the section on
baselines and result sources.

The expanded comparison follows the model taxonomy and benchmark
practices summarized in recent time-series forecasting studies
\citep{wang2024tssurvey}. It includes linear forecasting models such
as DLinear \citep{zeng2023dlinear}; patch-based and variate-wise
Transformers such as PatchTST \citep{nie2023patchtst} and iTransformer
\citep{liu2024itransformer}; two-dimensional and multi-scale temporal
models such as TimesNet \citep{wu2023timesnet} and TimeMixer
\citep{wang2024timemixer}; and periodic-memory methods such as CycleNet
\citep{lin2024cyclenet}. We also include TimeXer
\citep{wang2024timexer}, which incorporates exogenous information,
TimeFilter \citep{hu2025timefilter}, which performs patch-specific
spatial--temporal graph filtration, and retrieval-based forecasting
methods including RAFT \citep{han2025raft} and GTR
\citep{cao2026gtr}. DTAF \citep{lu2026dtaf} represents methods designed
to address non-stationarity through temporal stabilization and
frequency differencing.

The comparison further includes classical long-sequence Transformer
baselines, including Informer \citep{zhou2021informer}, Autoformer
\citep{wu2021autoformer}, and FEDformer \citep{zhou2022fedformer},
together with recurrent, convolutional, frequency-domain, state-space,
and mixing-based architectures reported in the extended benchmark.
This broad selection allows PhaseOT to be assessed against methods
with substantially different assumptions about temporal structure,
channel dependence, periodicity, retrieval, and computational
complexity.

\subsection{Expanded Dataset-Level Comparison}
\label{app:expanded_comparison}

Table~\ref{tab:dataset_level_30_models} reports the dataset-level
average MSE and MAE of 30 models. Each dataset value is averaged over
the four prediction horizons, and the final two columns are
macro-averaged over all eight datasets and 32 dataset--horizon cells.
The ranking is determined by overall MSE.

\begin{table*}[t]
\centering
\scriptsize
\setlength{\tabcolsep}{2.2pt}
\renewcommand{\arraystretch}{1.05}
\resizebox{\textwidth}{!}{
\begin{tabular}{c|l|cc|cc|cc|cc|cc|cc|cc|cc|cc}
\hline
\multirow{2}{*}{\textbf{Rank}}
& \multirow{2}{*}{\textbf{Model}}
& \multicolumn{2}{c|}{\textbf{ETTh1}}
& \multicolumn{2}{c|}{\textbf{ETTh2}}
& \multicolumn{2}{c|}{\textbf{ETTm1}}
& \multicolumn{2}{c|}{\textbf{ETTm2}}
& \multicolumn{2}{c|}{\textbf{Weather}}
& \multicolumn{2}{c|}{\textbf{Electricity}}
& \multicolumn{2}{c|}{\textbf{Traffic}}
& \multicolumn{2}{c|}{\textbf{Solar}}
& \multicolumn{2}{c}{\textbf{Overall}} \\
\cline{3-20}

& & MSE & MAE
& MSE & MAE
& MSE & MAE
& MSE & MAE
& MSE & MAE
& MSE & MAE
& MSE & MAE
& MSE & MAE
& MSE & MAE \\
\hline

1 & TimeFilter
& \secondbest{0.4202} & 0.4278
& \secondbest{0.3640} & 0.3965
& 0.3768 & 0.3933
& 0.2718 & 0.3208
& \secondbest{0.2393} & 0.2687
& \best{0.1583} & \best{0.2557}
& \best{0.4073} & \best{0.2682}
& 0.2233 & 0.2502
& \best{0.3076} & \secondbest{0.3226} \\

2 & PhaseOT
& \best{0.4054} & \secondbest{0.4270}
& \best{0.3401} & \best{0.3833}
& \best{0.3574} & \best{0.3716}
& 0.2690 & \best{0.3126}
& 0.2433 & \best{0.2642}
& \secondbest{0.1658} & \secondbest{0.2563}
& 0.4572 & \secondbest{0.2781}
& 0.2271 & \best{0.2402}
& \secondbest{0.3082} & \best{0.3167} \\

3 & GTR
& 0.4390 & 0.4338
& 0.3722 & 0.4005
& \secondbest{0.3672} & 0.3895
& \secondbest{0.2682} & 0.3153
& \best{0.2390} & \secondbest{0.2682}
& 0.1663 & 0.2595
& 0.4700 & 0.2800
& \best{0.1938} & \secondbest{0.2450}
& 0.3145 & 0.3240 \\

4 & TimeXer
& 0.4370 & 0.4368
& 0.3677 & 0.3955
& 0.3817 & 0.3967
& 0.2740 & 0.3217
& 0.2405 & 0.2707
& 0.1710 & 0.2697
& 0.4662 & 0.2872
& 0.2367 & 0.3020
& 0.3219 & 0.3350 \\

5 & CycleNet
& 0.4568 & 0.4405
& 0.3878 & 0.4093
& 0.3788 & 0.3963
& \best{0.2663} & \secondbest{0.3135}
& 0.2428 & 0.2708
& 0.1675 & 0.2590
& 0.4718 & 0.3008
& \secondbest{0.2100} & 0.2613
& 0.3227 & 0.3314 \\

6 & iTransformer
& 0.4543 & 0.4475
& 0.3830 & 0.4065
& 0.4070 & 0.4095
& 0.2883 & 0.3320
& 0.2578 & 0.2782
& 0.1782 & 0.2697
& 0.4280 & 0.2823
& 0.2333 & 0.2615
& 0.3287 & 0.3359 \\

7 & RAFT
& 0.4280 & 0.4328
& 0.3820 & 0.4095
& 0.3810 & 0.4005
& 0.2808 & 0.3300
& 0.2698 & 0.3088
& 0.1750 & 0.2715
& \secondbest{0.4138} & 0.2838
& 0.3010 & 0.3028
& 0.3289 & 0.3425 \\

8 & MultiPatchFormer
& 0.4386 & 0.4427
& 0.3707 & 0.3992
& 0.3807 & 0.3967
& 0.2789 & 0.3258
& 0.2548 & 0.2776
& 0.1973 & 0.2817
& 0.4918 & 0.3248
& 0.2462 & 0.2872
& 0.3324 & 0.3420 \\

9 & PatchTST
& 0.4688 & 0.4545
& 0.3867 & 0.4068
& 0.3872 & 0.4002
& 0.2807 & 0.3260
& 0.2585 & 0.2725
& 0.2047 & 0.2903
& 0.4810 & 0.3000
& 0.2700 & 0.3070
& 0.3422 & 0.3447 \\

10 & DTAF
& 0.4404 & \best{0.4235}
& 0.3676 & \secondbest{0.3885}
& 0.3853 & \secondbest{0.3824}
& 0.2824 & 0.3212
& 0.2572 & 0.2724
& 0.2075 & 0.2848
& 0.5270 & 0.3087
& 0.2993 & 0.2860
& 0.3458 & 0.3334 \\

11 & PAttn
& 0.4552 & 0.4454
& 0.3693 & 0.3977
& 0.3837 & 0.3956
& 0.2837 & 0.3313
& 0.2612 & 0.2821
& 0.2083 & 0.2882
& 0.5322 & 0.3394
& 0.2777 & 0.2955
& 0.3464 & 0.3469 \\

12 & SCINet
& 0.4946 & 0.4723
& 0.4244 & 0.4363
& 0.4023 & 0.4089
& 0.2896 & 0.3322
& 0.2543 & 0.2810
& 0.1876 & 0.2893
& 0.5403 & 0.3549
& 0.2474 & 0.2877
& 0.3551 & 0.3578 \\

13 & TimesNet
& 0.4984 & 0.4792
& 0.4013 & 0.4176
& 0.4288 & 0.4242
& 0.2959 & 0.3303
& 0.2625 & 0.2887
& 0.1963 & 0.2946
& 0.6275 & 0.3343
& 0.2719 & 0.2963
& 0.3728 & 0.3581 \\

14 & TiDE
& 0.4808 & 0.4639
& 0.3967 & 0.4158
& 0.4189 & 0.4118
& 0.2892 & 0.3315
& 0.2755 & 0.2933
& 0.2201 & 0.2992
& 0.6386 & 0.3881
& 0.3748 & 0.3648
& 0.3868 & 0.3710 \\

15 & WPMixer
& 0.4548 & 0.4449
& 0.3928 & 0.4136
& 0.4215 & 0.4120
& 0.2894 & 0.3314
& 0.2810 & 0.3042
& 0.2333 & 0.3195
& 0.6396 & 0.4238
& 0.4094 & 0.4137
& 0.3903 & 0.3829 \\

16 & TimeMixer
& 0.4760 & 0.4618
& 0.3865 & 0.4082
& 0.4603 & 0.4444
& 0.2897 & 0.3347
& 0.2657 & 0.2876
& 0.2434 & 0.3359
& 0.6562 & 0.4117
& 0.3684 & 0.4015
& 0.3933 & 0.3857 \\

17 & SegRNN
& 0.4831 & 0.4666
& 0.3860 & 0.4138
& 0.4008 & 0.4139
& 0.2783 & 0.3267
& 0.2530 & 0.2992
& 0.2320 & 0.3186
& 0.8528 & 0.4278
& 0.2633 & 0.3193
& 0.3937 & 0.3732 \\

18 & MICN
& 0.5478 & 0.5307
& 0.6539 & 0.5563
& 0.3862 & 0.4215
& 0.3628 & 0.4023
& 0.2840 & 0.3462
& 0.1859 & 0.2971
& 0.5452 & 0.3282
& 0.2165 & 0.2573
& 0.3978 & 0.3925 \\

19 & DLinear
& 0.4557 & 0.4518
& 0.5587 & 0.5152
& 0.4030 & 0.4068
& 0.3500 & 0.4007
& 0.2652 & 0.3167
& 0.2117 & 0.3002
& 0.6245 & 0.3832
& 0.3297 & 0.4010
& 0.3998 & 0.3970 \\

20 & MambaSimple
& 0.5107 & 0.4885
& 0.4163 & 0.4266
& 0.4648 & 0.4491
& 0.3378 & 0.3586
& 0.2930 & 0.3134
& 0.2068 & 0.3084
& 0.6848 & 0.3843
& 0.2910 & 0.3204
& 0.4007 & 0.3812 \\

21 & FreTS
& 0.4859 & 0.4837
& 0.6868 & 0.5811
& 0.4096 & 0.4189
& 0.3440 & 0.3821
& 0.2474 & 0.2903
& 0.2037 & 0.2913
& 0.5669 & 0.3561
& 0.2633 & 0.3125
& 0.4009 & 0.3895 \\

22 & FEDformer
& 0.4870 & 0.4845
& 0.4229 & 0.4441
& 0.4499 & 0.4559
& 0.3008 & 0.3457
& 0.3176 & 0.3580
& 0.2638 & 0.3715
& 0.6540 & 0.4166
& 0.3229 & 0.4163
& 0.4024 & 0.4116 \\

23 & Crossformer
& 0.5623 & 0.5377
& 1.0602 & 0.7557
& 0.4505 & 0.4536
& 0.5189 & 0.4935
& 0.2467 & 0.2989
& 0.1936 & 0.2930
& 0.5961 & 0.3390
& 0.2101 & 0.2595
& 0.4798 & 0.4289 \\

24 & Autoformer
& 0.5053 & 0.4887
& 0.4263 & 0.4466
& 0.6094 & 0.5187
& 0.3077 & 0.3512
& 0.3397 & 0.3784
& 0.2432 & 0.3481
& 0.7072 & 0.4465
& 0.9092 & 0.7452
& 0.5060 & 0.4654 \\

25 & LightTS
& 0.5392 & 0.5179
& 1.0044 & 0.7145
& 0.4544 & 0.4607
& 0.7289 & 0.6012
& 0.2502 & 0.3026
& 0.2455 & 0.3439
& 0.6349 & 0.4073
& 0.2557 & 0.3239
& 0.5141 & 0.4590 \\

26 & TSMixer
& 0.5942 & 0.5601
& 1.8410 & 1.1130
& 0.4946 & 0.4816
& 0.8396 & 0.6856
& 0.2428 & 0.3071
& 0.2175 & 0.3234
& 0.5701 & 0.3829
& 0.2170 & 0.2959
& 0.6271 & 0.5187 \\

27 & Pyraformer
& 0.9787 & 0.7823
& 2.2468 & 1.2337
& 0.7131 & 0.6202
& 0.9859 & 0.7229
& 0.3213 & 0.3741
& 0.3697 & 0.4426
& 0.7947 & 0.4587
& 0.2621 & 0.3411
& 0.8341 & 0.6220 \\

28 & Transformer
& 1.0125 & 0.7807
& 2.4224 & 1.2957
& 0.7507 & 0.6325
& 1.0628 & 0.8108
& 0.4049 & 0.4594
& 0.3375 & 0.4146
& 0.7335 & 0.4136
& 0.2222 & 0.2788
& 0.8683 & 0.6358 \\

29 & Informer
& 1.1897 & 0.8561
& 2.4005 & 1.2546
& 0.8816 & 0.6777
& 1.0875 & 0.7802
& 0.8956 & 0.7128
& 0.5893 & 0.5796
& 1.2316 & 0.6741
& 0.4059 & 0.4001
& 1.0852 & 0.7419 \\

30 & Reformer
& 1.0825 & 0.8080
& 2.6808 & 1.3285
& 1.0077 & 0.7557
& 1.6256 & 0.9683
& 0.9032 & 0.6976
& 0.3923 & 0.4506
& 0.8046 & 0.4511
& 0.5708 & 0.5278
& 1.1334 & 0.7485 \\

\hline
\end{tabular}
}
\caption{Dataset-level and overall forecasting performance of 30
models. Each dataset entry reports average MSE and MAE over prediction
horizons $\{96,192,336,720\}$. Overall MSE and MAE are macro-averaged
over eight datasets and 32 dataset--horizon evaluation cells. Models
are ranked according to overall MSE. Entries for GTR, RAFT, TimeXer,
iTransformer, CycleNet, PatchTST, and DLinear follow \citet{cao2026gtr},
and those for TimeFilter follow \citet{hu2025timefilter}. Best and
second-best results are shown in \best{red} and \secondbest{blue};
lower is better.}
\label{tab:dataset_level_30_models}
\end{table*}

\begin{figure*}[t]
\centering
\begin{minipage}[t]{0.59\textwidth}
    \centering
    \includegraphics[width=\linewidth]
    {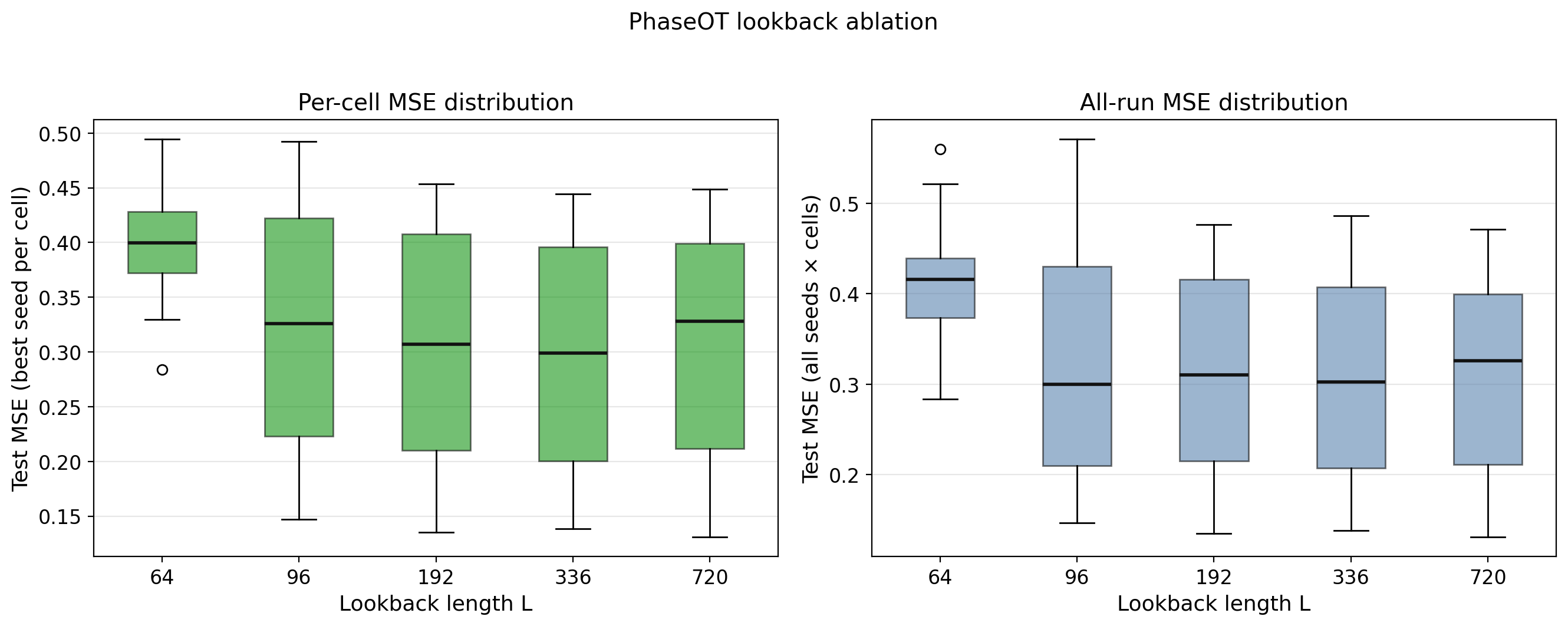}

    {\small (a) Per-cell and all-run MSE distributions.}
\end{minipage}
\hfill
\begin{minipage}[t]{0.39\textwidth}
    \centering
    \includegraphics[width=\linewidth]
    {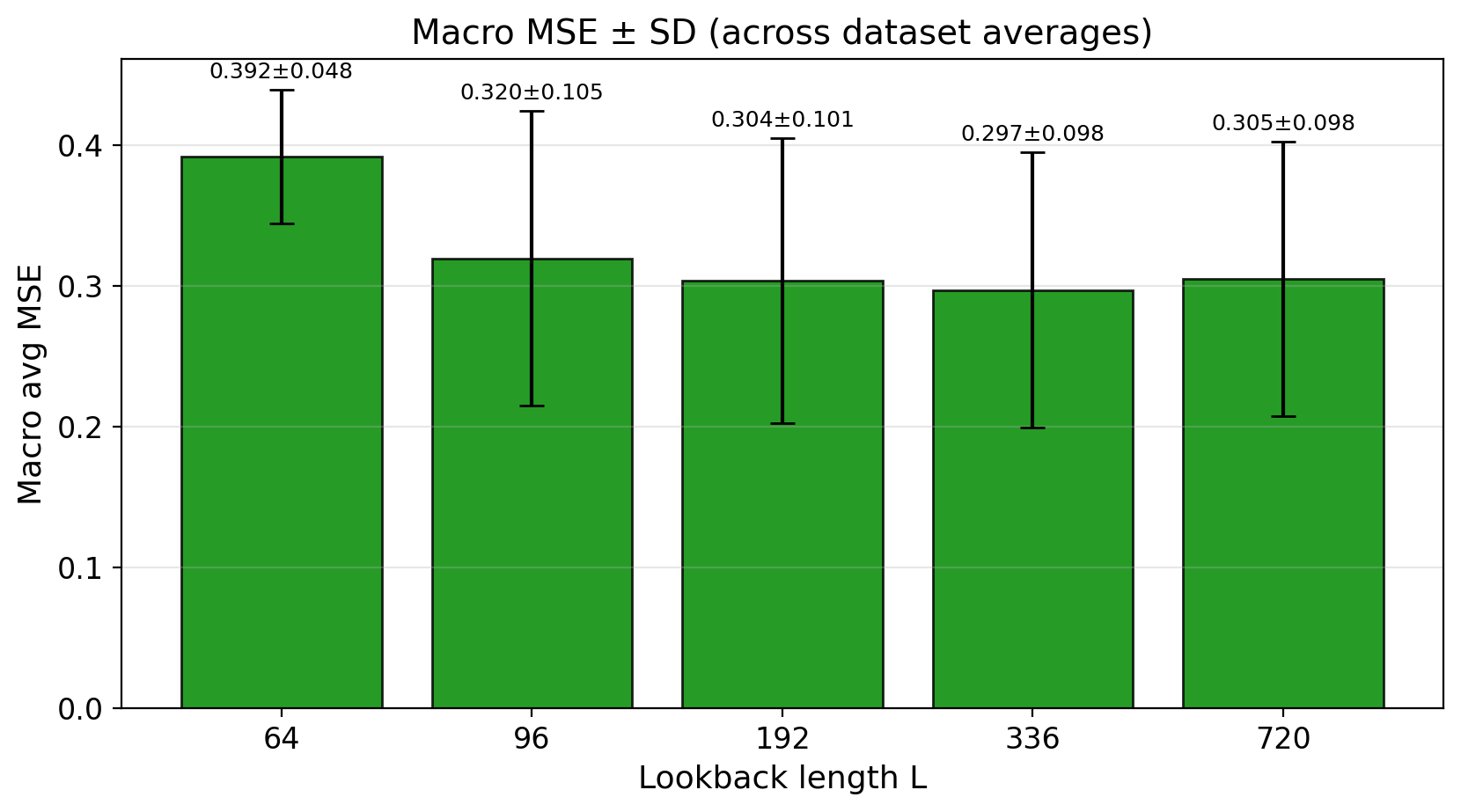}

    {\small (b) Macro MSE and standard deviation.}
\end{minipage}

\caption{Sensitivity of PhaseOT to the input lookback length.
Panel (a) shows the distribution of test MSE across dataset--horizon
cells and independent runs. Panel (b) reports the mean and standard
deviation across the eight dataset-level average MSEs. The sweep was
run separately from the main experiments, with different seeds. The
benchmark configuration uses $L=96$; the other settings form a
PhaseOT-only sensitivity analysis.}
\label{fig:lookback_ablation}
\end{figure*}

\begin{figure*}[t]
\centering

\begin{minipage}[t]{0.44\textwidth}
\centering
\includegraphics[width=\linewidth]
{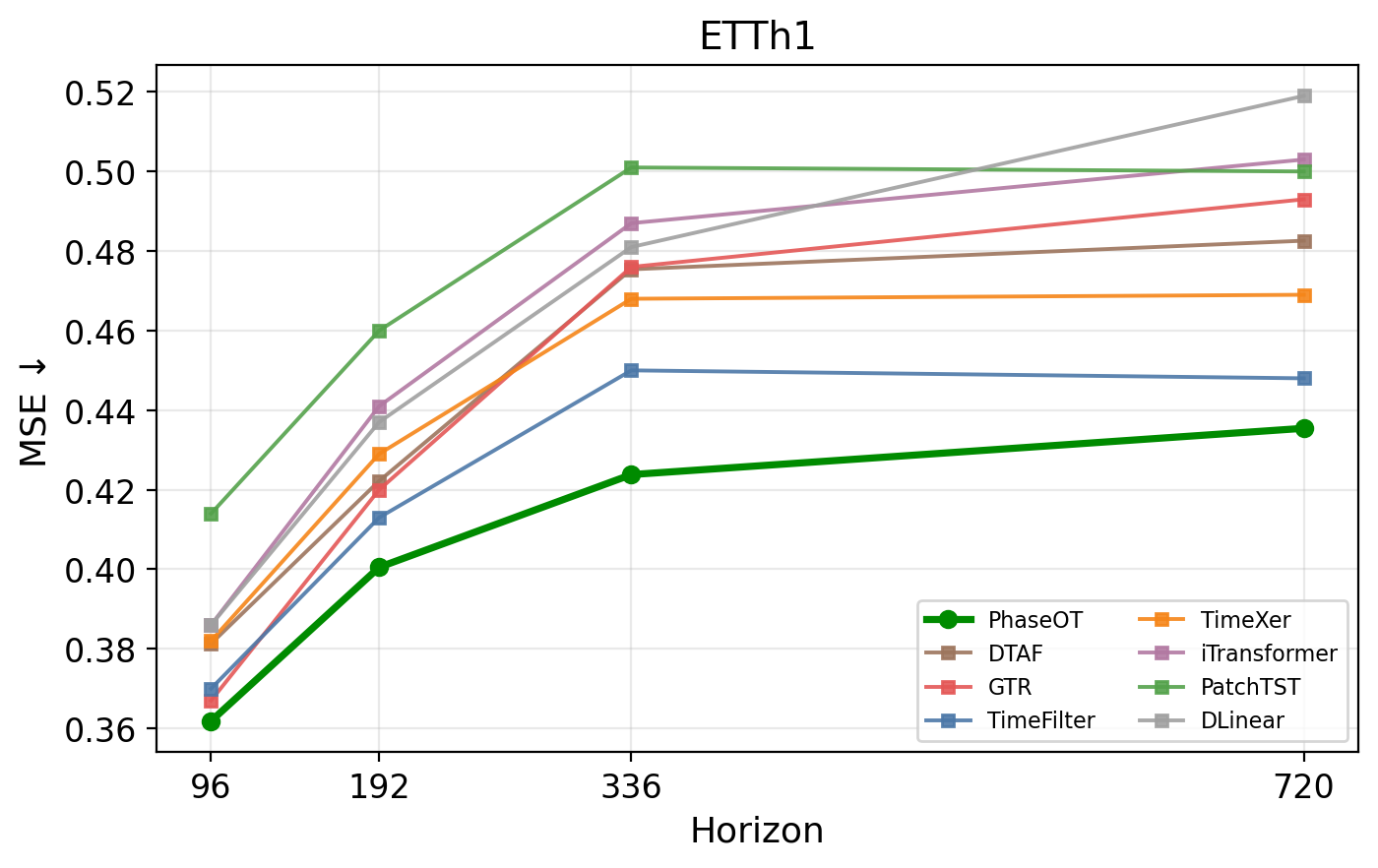}

{\small (a) ETTh1.}
\end{minipage}
\hspace{0.04\textwidth}
\begin{minipage}[t]{0.44\textwidth}
\centering
\includegraphics[width=\linewidth]
{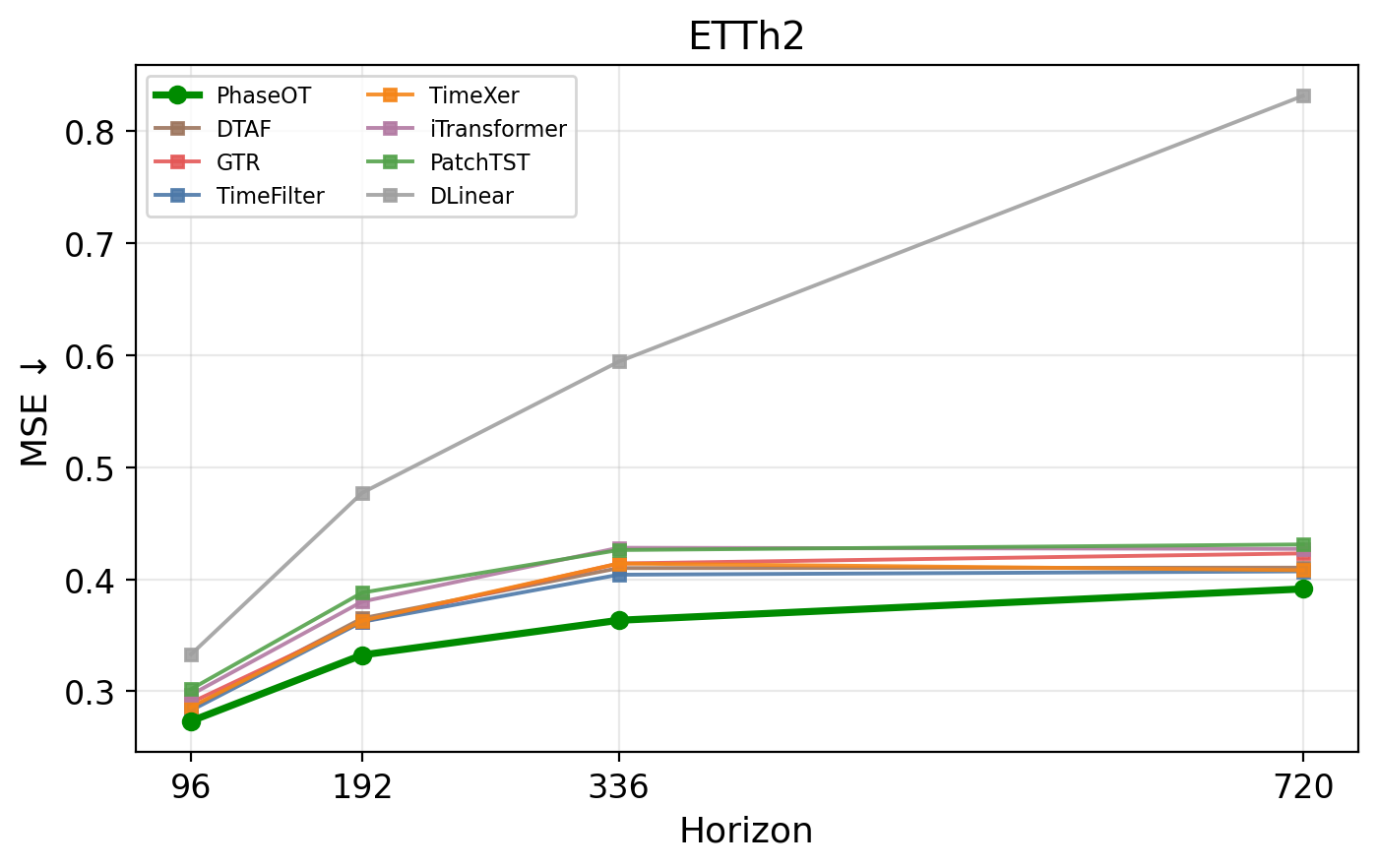}

{\small (b) ETTh2.}
\end{minipage}

\vspace{0.1cm}

\begin{minipage}[t]{0.44\textwidth}
\centering
\includegraphics[width=\linewidth]
{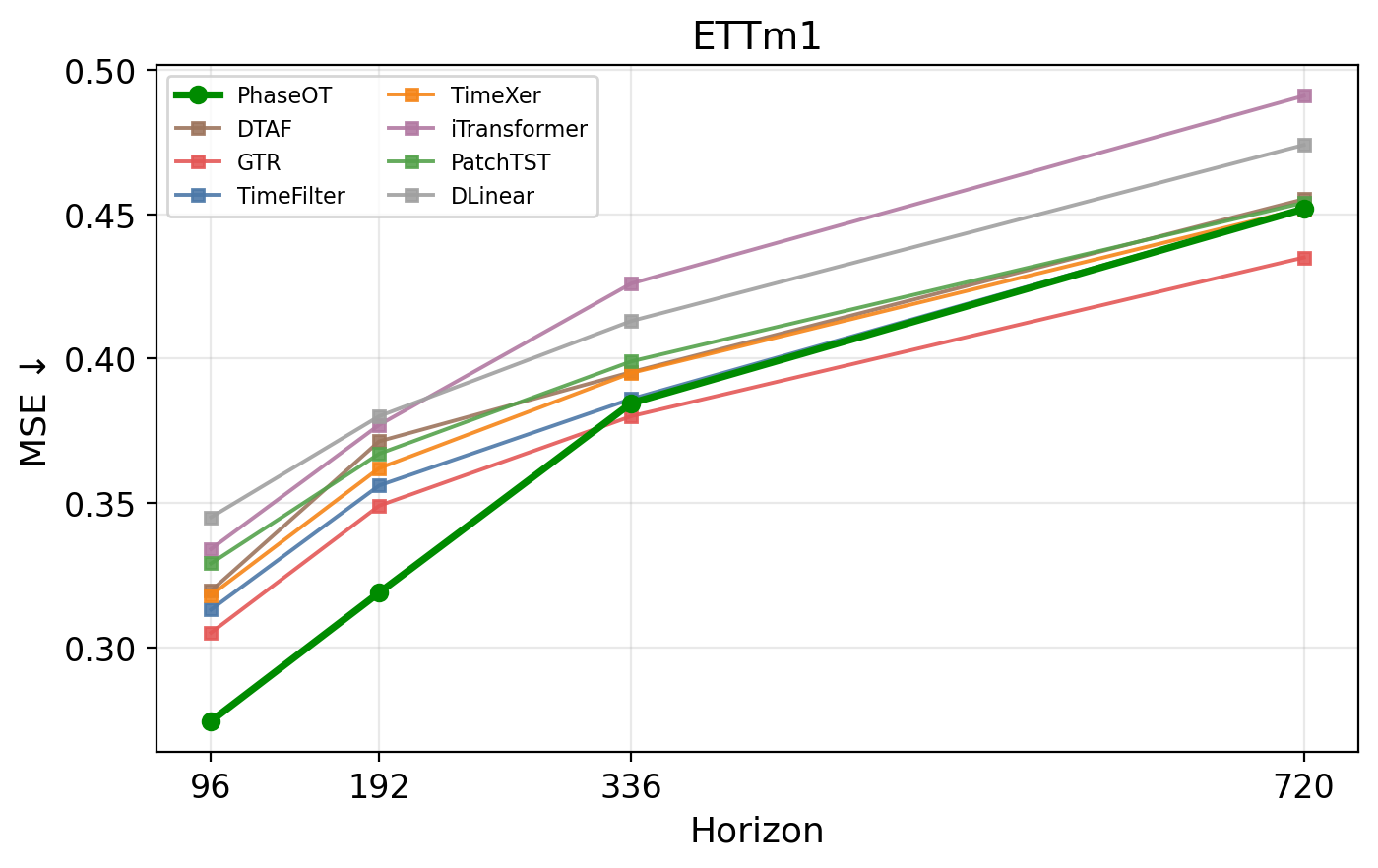}

{\small (c) ETTm1.}
\end{minipage}
\hspace{0.04\textwidth}
\begin{minipage}[t]{0.44\textwidth}
\centering
\includegraphics[width=\linewidth]
{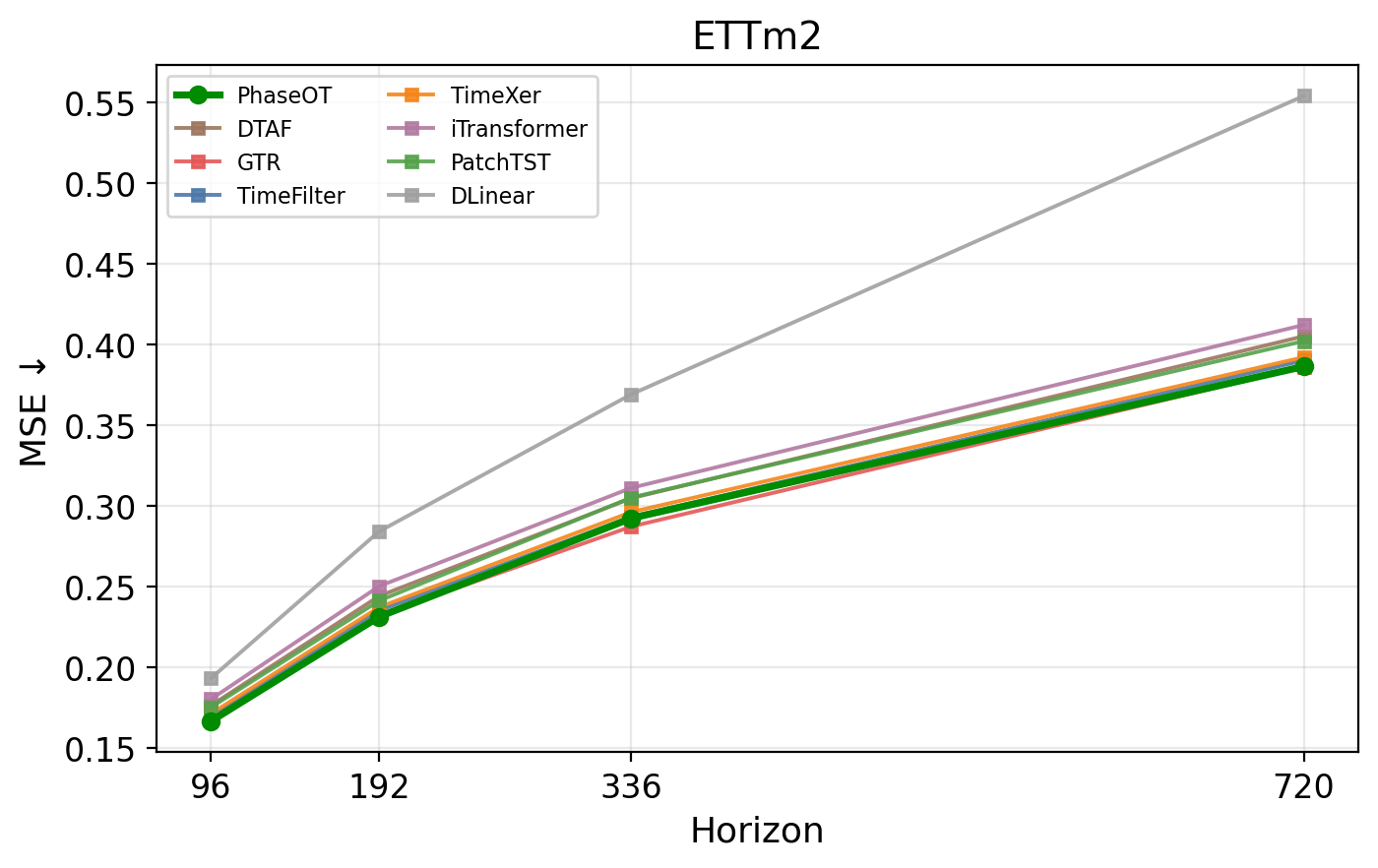}

{\small (d) ETTm2.}
\end{minipage}

\caption{MSE as a function of prediction horizon on the four ETT
benchmarks. PhaseOT is compared with DTAF, GTR, TimeFilter, TimeXer,
iTransformer, PatchTST, and DLinear for
$H\in\{96,192,336,720\}$. Lower values are better.}
\label{fig:mse_vs_horizon_ett}
\end{figure*}


\paragraph{Overall ranking.}
TimeFilter obtains the lowest overall MSE of $0.3076$, while PhaseOT is a close second with $0.3082$. The absolute difference is only
$0.0006$, corresponding to approximately $0.20\%$ relative to the
TimeFilter score. In contrast, PhaseOT achieves the best overall MAE
of $0.3167$, improving over TimeFilter's $0.3226$ by approximately
$1.8\%$. These results indicate that the two methods provide
complementary advantages: TimeFilter is marginally stronger under the
global squared-error aggregate, whereas PhaseOT provides the best
absolute-error performance.

\paragraph{Performance on ETT benchmarks.}
PhaseOT achieves the best average MSE on ETTh1, ETTh2, and ETTm1,
with scores of $0.4054$, $0.3401$, and $0.3574$, respectively. Relative
to TimeFilter, these values correspond to MSE reductions of
approximately $3.5\%$, $6.6\%$, and $5.1\%$. PhaseOT also achieves
the best average MAE on ETTh2, ETTm1, and ETTm2. These gains are
consistent with the premise of the method, namely that resolving a
small set of neighboring phase hypotheses helps most when the series
has persistent periodic structure and moderate phase displacement.

\paragraph{Performance on high-dimensional datasets.}
On Electricity, PhaseOT obtains the second-best MSE and MAE, while
TimeFilter achieves the lowest values. On Traffic, PhaseOT ranks fourth
in MSE, behind TimeFilter, RAFT, and iTransformer, and second in MAE,
within $3.7\%$ of TimeFilter. Traffic has 862 sensors with strongly
location-dependent behavior, whereas PhaseOT shares one transport
posterior across all channels, so a single offset distribution must
serve every sensor. This matches the limitation discussed in the main
paper and motivates channel-grouped transport or channel-conditioned
phase memories.

\paragraph{Performance on Weather and Solar-Energy.}
On Weather, PhaseOT achieves the best MAE but ranks sixth in MSE,
$0.0043$ behind GTR. On Solar-Energy, it again obtains the best MAE but
ranks eighth in MSE. Both datasets are sampled every 10 minutes, so
$P=24$ covers four hours and does not match the daily cycle (see
Datasets and Splits). The gap between the MAE and MSE ranks also
indicates that PhaseOT tracks the typical trajectory well, whereas rare
extremes, which barycentric resolution smooths, produce occasional
large errors that weigh more heavily under squared error.

\paragraph{Interpretation of the aggregate results.}
No single model dominates every dataset. GTR attains the lowest MSE on
Weather and Solar-Energy, CycleNet on ETTm2, and TimeFilter on
Electricity and Traffic. PhaseOT has the lowest MSE on ETTh1, ETTh2,
and ETTm1, the best MAE on five datasets, the second-best MAE on the
other three, and the best overall MAE. Its strength is therefore
consistent absolute error across datasets with different sampling
rates and channel counts.

\begin{figure*}[t]
\centering
\includegraphics[
    width=0.74\textwidth,
    trim={8 8 8 8},
    clip
]{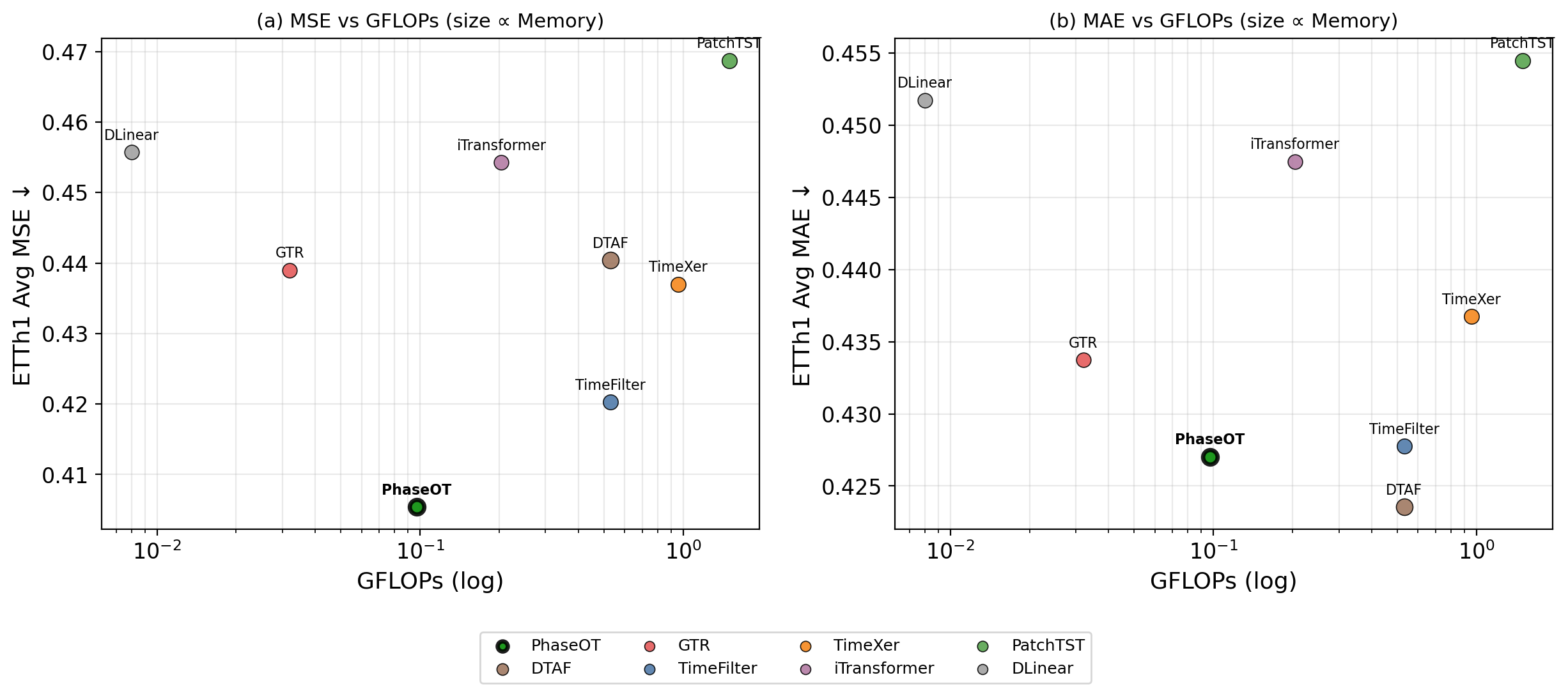}
\caption{Accuracy--efficiency comparison on ETTh1. The left panel
reports average MSE against GFLOPs, and the right panel reports average
MAE against GFLOPs. GFLOPs are shown on a logarithmic scale, and marker
area is proportional to inference memory. Better trade-offs lie toward
the lower-left corner.}
\label{fig:accuracy_efficiency_etth1}
\end{figure*}

\begin{figure*}[t]
\centering
\includegraphics[
    width=0.86\textwidth,
    trim={8 8 8 8},
    clip
]{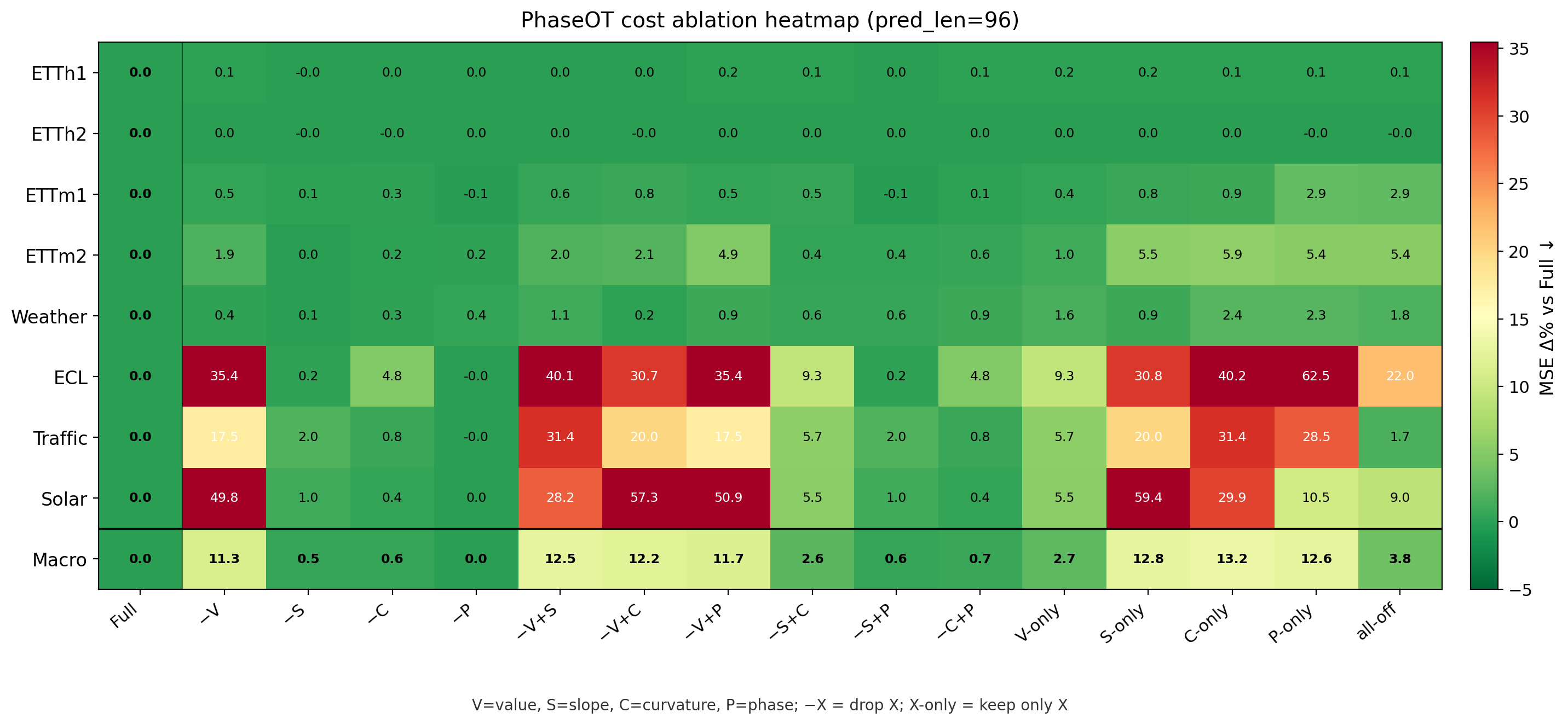}
\caption{Structural-cost ablation at prediction length 96. Each cell
reports the percentage change in MSE relative to the complete PhaseOT
cost. V, S, C, and P denote value, slope, curvature, and relative-phase
terms. The notation $-\mathrm{X}$ removes term X, while
$\mathrm{X}$-only retains only that term. Positive values indicate
degradation relative to the full model.}
\label{fig:cost_ablation_heatmap}
\end{figure*}

\subsection{Sensitivity to Lookback Length}
\label{app:lookback_sensitivity}

The main experiments use $L=96$ to preserve direct comparability with
the unified forecasting protocol. We additionally evaluate
$L\in\{64,96,192,336,720\}$ to determine whether the proposed phase
alignment remains effective when the available historical context
changes.

Figure~\ref{fig:lookback_ablation} shows that $L=64$ is insufficient
for reliable phase resolution, yielding a macro MSE of approximately
$0.392$. Increasing the context to $L=96$ substantially improves the
result to approximately $0.320$. The error decreases further for
$L=192$ and reaches its minimum at $L=336$, with macro MSE values of
approximately $0.304$ and $0.297$, respectively. Extending the
lookback to $L=720$ does not provide an additional improvement and
slightly increases the macro MSE to approximately $0.305$. Because these
runs are separate from those of Table~\ref{tab:dataset_level_30_models}
and use different seeds, the $L=96$ value here ($0.320$) does not
coincide with the overall MSE in that table ($0.3082$); only the trend
across $L$ should be read from this figure.

The trend suggests that PhaseOT benefits from sufficient history,
since longer contexts expose more repeated cycle segments and give
more evidence for discriminating among neighboring phase hypotheses,
whereas a very long lookback can also include outdated regimes. The
improvement saturates rather than increasing monotonically. The
baselines were not re-run at longer lookbacks, so this sweep does not
show whether PhaseOT benefits more from long context than other
methods. All comparisons in the main paper and in
Table~\ref{tab:dataset_level_30_models} use $L=96$ for every model; the
better $L=336$ result is not substituted into any benchmark.

\begin{figure*}[t]
\centering
\begin{minipage}[t]{0.495\textwidth}
\centering
\includegraphics[width=\linewidth]{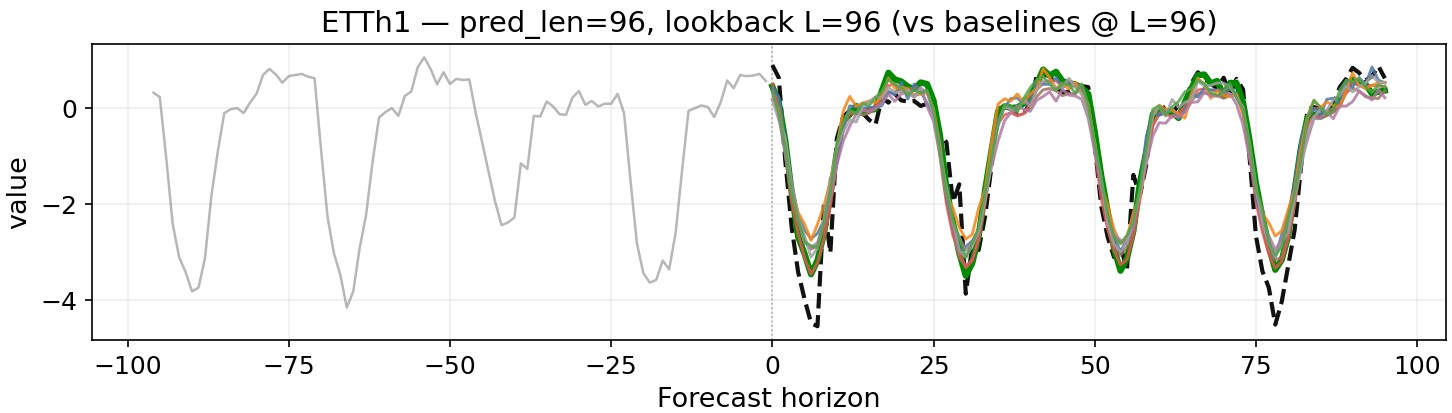}

{\small (a) ETTh1.}
\end{minipage}
\hfill
\begin{minipage}[t]{0.495\textwidth}
\centering
\includegraphics[width=\linewidth]{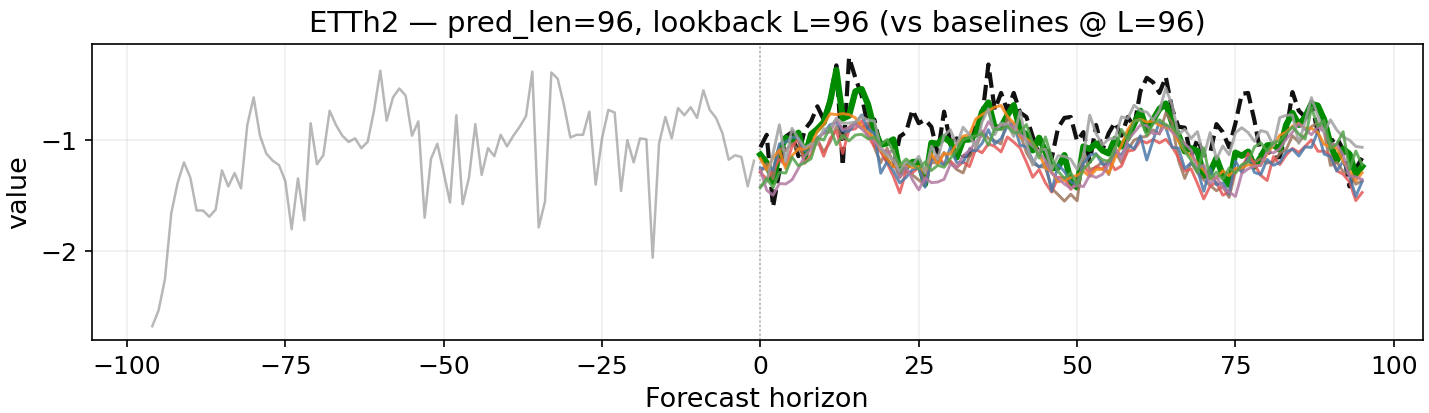}

{\small (b) ETTh2.}
\end{minipage}

\medskip

\begin{minipage}[t]{0.495\textwidth}
\centering
\includegraphics[width=\linewidth]{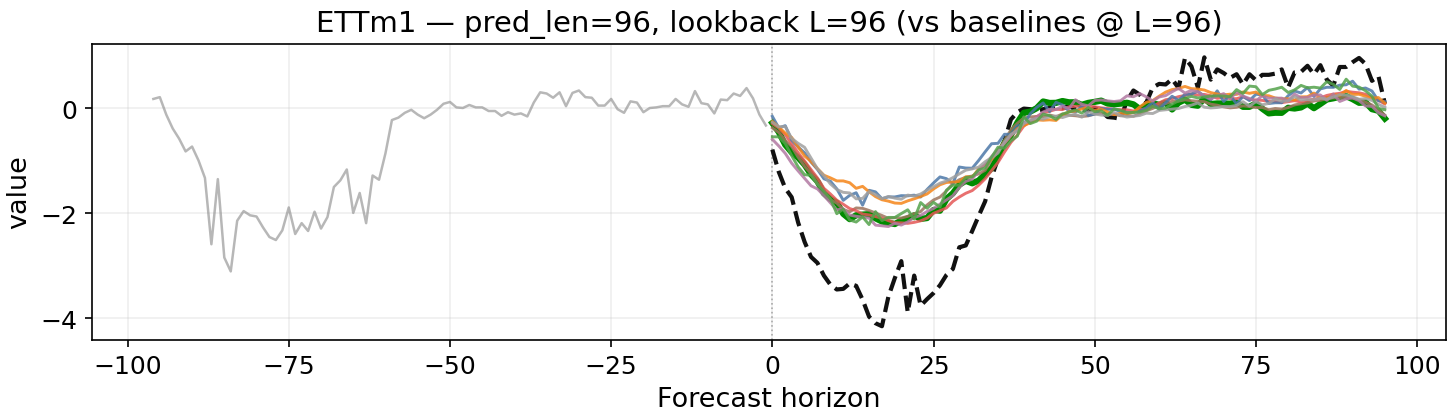}

{\small (c) ETTm1.}
\end{minipage}
\hfill
\begin{minipage}[t]{0.495\textwidth}
\centering
\includegraphics[width=\linewidth]{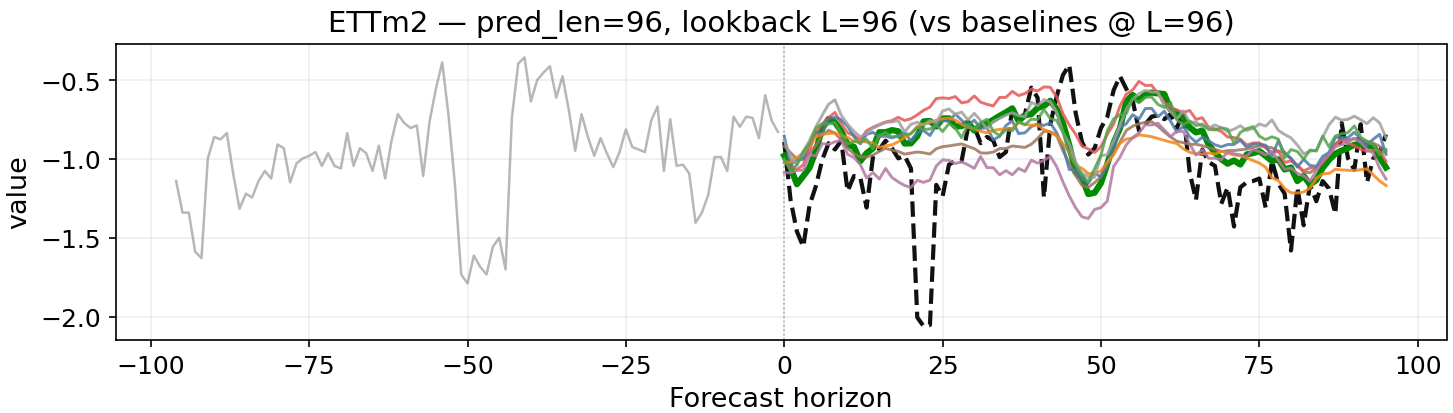}

{\small (d) ETTm2.}
\end{minipage}

\medskip

\includegraphics[width=0.62\textwidth]{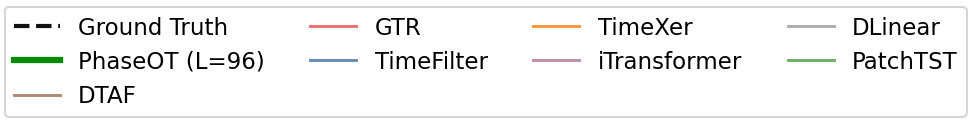}

\caption{Prediction versus ground truth on one test window of each ETT
dataset at prediction length 96. PhaseOT and all baselines use input
length $L=96$.}
\label{fig:pred_gt_l96}
\end{figure*}

\subsection{Horizon-Wise Forecasting Behavior}
\label{app:horizon_analysis}

Figure~\ref{fig:mse_vs_horizon_ett} provides a horizon-wise view of
the ETT results. On ETTh1 and ETTh2, PhaseOT remains below the
comparison methods across all four horizons, showing that its advantage
is not restricted to short-term extrapolation. The improvement is
especially visible at longer horizons, where a correct phase hypothesis
can prevent errors from accumulating across repeated cycles.

On ETTm1, PhaseOT performs particularly well at horizons 96 and 192,
remains competitive at 336, and approaches the strongest methods at
720. On ETTm2, the leading models are closely grouped, with PhaseOT,
GTR, TimeFilter, and TimeXer exhibiting similar horizon-wise trends.
This dataset contains smoother and more regular short-period dynamics,
so several periodic or retrieval-based methods can identify useful
temporal structure.

Across the four datasets, all methods exhibit increasing error as the
forecasting horizon grows. On ETTh1 and ETTh2, however, the MSE of
PhaseOT grows the least between $H=96$ and $H=720$ among the compared
methods, so its advantage persists at long horizons.

\subsection{Accuracy--Efficiency Trade-Off}
\label{app:accuracy_efficiency}

Figure~\ref{fig:accuracy_efficiency_etth1} compares predictive
performance with computational cost. PhaseOT occupies the
low-compute region while achieving the lowest average MSE among the
displayed methods. Its computational requirement is substantially below
that of patch-based and inverted-Transformer baselines such as
PatchTST \citep{nie2023patchtst}, TimeXer
\citep{wang2024timexer}, and iTransformer
\citep{liu2024itransformer}. DTAF obtains a slightly lower MAE on
ETTh1, but PhaseOT provides a stronger MSE--compute trade-off. This
figure reports absolute costs on ETTh1; how these costs grow with the
number of channels is reported as ratios in Figure~4 of the main paper.

This follows from the structure of the model: retrieval and transport
scale with the small candidate count $K$, and the model forms neither an
$L\times L$ temporal attention matrix nor a dense $C\times C$ channel
transformation.

\subsection{Structural-Cost Ablation}
\label{app:cost_ablation}

The ground cost in Eq.~(\ref{eq:app_complete_cost}) combines value,
slope, curvature, and relative-phase discrepancies. The heatmap in
Figure~\ref{fig:cost_ablation_heatmap} evaluates both leave-one-term-out
and restricted-component variants.

\paragraph{Value discrepancy.}
Removing the value term produces the largest single-component macro
degradation, approximately $11.3\%$. The effect is particularly large
on Electricity, Traffic, and Solar-Energy. These datasets contain many
channels or heterogeneous amplitudes, making direct state compatibility
essential for rejecting structurally implausible phase candidates.

\paragraph{Slope and curvature.}
Removing slope or curvature causes smaller macro degradations of
approximately $0.5\%$ and $0.6\%$. Although their isolated effects are
modest, they improve discrimination when two candidate trajectories
have similar values but different local direction or bending behavior.
Their contribution is therefore complementary rather than dominant.

\paragraph{Relative phase.}
Removing the offset term changes the macro MSE by less than $0.1\%$.
This is expected: the term depends only on the candidate index, so it
leaves the converged transport plan unchanged (see the Log-Domain
Sinkhorn Solver section) and acts only through the normalized cost
weights and the confidence signal. Phase information enters mainly
through candidate construction around the calendar index and through
data-dependent structural matching. In the phase-only variant the plan
reduces to $\mathbf{a}\mathbf{b}^{\top}$, so the prior alone sets the
posterior; this variant is $12.6\%$ worse than the full cost.

\paragraph{Combined removals and single-term variants.}
Removing value together with any other term increases the macro MSE by
$11.7$--$12.5\%$, and keeping only slope, curvature, or phase increases
it by $12.6$--$13.2\%$, mostly through Electricity, Traffic, and
Solar-Energy. Variants that keep the value term stay within $2.7\%$ of
the full cost. No reduced cost matches the full cost on every dataset,
which supports a composite structural geometry over a nearest-value
rule or a single hand-designed similarity measure.

\subsection{Qualitative Forecasting Examples}
\label{app:qualitative_results}

In Figure~\ref{fig:pred_gt_l96}, every model, PhaseOT included, uses
$L=96$, so the panels are directly comparable. They show forecast shape
and phase behavior; accuracy claims rest on the aggregate results.

On ETTh1, PhaseOT places the four repeated troughs at the right times
but, like the baselines, does not reach the deepest ground-truth
values. On ETTh2, it follows the local level and oscillation but
overshoots one early peak. On ETTm1, every model underestimates the
depth of the broad downward transition while recovering its timing.
On ETTm2, all forecasts are smoother than the ground truth and miss the
isolated sharp dip. As discussed in the main paper, when no retrieved
hypothesis matches a rare event, barycentric resolution attenuates it.

\subsection{Summary of Additional Evidence}
\label{app:additional_summary}

The additional experiments support four conclusions. First, PhaseOT
has the best overall MAE among the 30 models and an overall MSE within
$0.20\%$ of the best model. Second, its gains are largest on the ETT
datasets, where the calendar index specifies the dominant daily cycle.
Third, in a PhaseOT-only sweep, the error decreases from $L=64$ to
$L=336$ and rises slightly at $L=720$. Fourth, the complete
value--slope--curvature--phase cost is more reliable than any reduced
cost, with value matching as the dominant term.

The results also delimit where PhaseOT applies. A transport posterior
shared across channels is less effective on heterogeneous sensor
systems such as Traffic; a cycle length that does not match the daily
cycle, as for the 10-minute Weather and Solar-Energy data, coincides
with the lowest MSE ranks; and barycentric resolution can smooth rare
transitions. These observations motivate channel-grouped transport,
channel-conditioned or multi-period phase memories, and mode-seeking
resolution as future work.

\bibliography{references}


\end{document}